\documentclass[sn-mathphys-num,twocolumn,otfmath]{lucid}
\usepackage[dvipsnames,table]{xcolor}
\usepackage{amsmath,amssymb}
\usepackage{xspace,graphicx,booktabs,etoolbox}
\usepackage[shortlabels,inline]{enumitem}
\setlist[itemize]{noitemsep,leftmargin=*,topsep=0em}
\usepackage[capitalize]{cleveref}
\crefname{section}{Sec.}{Secs.}
\Crefname{section}{Section}{Sections}
\crefname{table}{Tab.}{Tabs.}
\Crefname{table}{Table}{Tables}
\newtoggle{cvprfinal}
\usepackage{amsfonts}
\usepackage{textcomp,multirow,makecell,adjustbox,array,tabularx}
\newcommand{\CodeLink}{\href{https://github.com/YZCU/GeoFocus}{this https URL}}
\newcommand{\CodeSentence}{Code and models will be released at \CodeLink.}
\usepackage{bm,pifont,colortbl}
\usepackage{algorithm}
\usepackage{algorithmic}
\usepackage{placeins}
\renewcommand{\topfraction}{0.95}

\definecolor{rankred}{RGB}{255,0,0}
\definecolor{rankgreen}{RGB}{0,170,0}

\definecolor{rkred}{RGB}{214,39,40}\definecolor{rkgreen}{RGB}{44,160,44}\definecolor{rkblue}{RGB}{31,119,180}\definecolor{rkmagenta}{RGB}{180,70,160}
\newcommand{\rkone}[1]{\textcolor{rkred}{\textbf{#1}}}\newcommand{\rktwo}[1]{\textcolor{rkgreen}{\textbf{#1}}}
\newcommand{\rkthree}[1]{\textcolor{rkblue}{\textbf{#1}}}\newcommand{\rkfour}[1]{\textcolor{rkmagenta}{\textbf{#1}}}
\newcommand{\rklegend}{\rkone{Red}, \rktwo{green}, \rkthree{blue}, and \rkfour{magenta} mark the first to fourth highest results of each column.}
\newcommand{\uniformrowbottomrule}{\noalign{\kern-.5\heavyrulewidth\hrule height\heavyrulewidth}}
\newcommand{\uniformtablerows}{%
  \renewcommand{\arraystretch}{1}\setlength{\extrarowheight}{0pt}%
  \setlength{\aboverulesep}{1.1pt}\setlength{\belowrulesep}{0.3pt}%
  \setbox\strutbox\hbox{\vrule height8pt depth3pt width0pt}%
  \let\bottomrule\uniformrowbottomrule}
\newcommand{\compactrowrule}{\noalign{\kern-.5\lightrulewidth\hrule height\lightrulewidth\kern-.5\lightrulewidth}}
\newcommand{\tablenote}[2]{%
  \par\vspace{3pt}\nointerlineskip\noindent
  \parbox[t]{#1}{\normalfont\fontsize{7}{8.3}\selectfont\leftskip=0pt\rightskip=0pt
    \parfillskip=0pt plus1fil\parindent=0pt\parskip=0pt #2\par}\par}
\definecolor{oursrow}{rgb}{0.92,0.95,1.0}
\definecolor{grayc}{gray}{0.45}
\newcommand{\method}{GeoFocus\xspace}

\newcommand{\cmark}{\ding{51}}
\newcommand{\xmark}{\ding{55}}

\DeclareMathOperator*{\argmax}{arg\,max}
\makeatletter
\newcommand\SuppFloatBarrier{\FloatBarrier
  \ifdim\pagegoal=\maxdimen\ifx\@dbltoplist\@empty\ifx\@toplist\@empty
    \global\@colht\textheight\global\@colroom\textheight\global\vsize\textheight
  \fi\fi\fi}
\makeatother
\newcommand{\lnPtHoRawAvg}{1.6}
\newcommand{\lnPtHoRelAvg}{55.5}
\newcommand{\lnAccMMEC}{48.50}
\newcommand{\lnAccMMEOv}{52.25}
\newcommand{\lnAccMMEWa}{59.82}
\newcommand{\lnFinGRO}{61.76}
\newcommand{\lnFinMME}{60.19}
\newcommand{\lnFinVQA}{31.99}
\newcommand{\lnFinXLRS}{67.95}
\newcommand{\lnMeanWmZr}{53.55}
\newcommand{\lnMeanfinal}{55.47}
\newcommand{\lnMeanlensonly}{54.69}
\newcommand{\lnMeanlzonly}{54.50}
\newcommand{\lnRouteLensGRO}{65.0}
\newcommand{\lnRouteLensMME}{42.3}
\newcommand{\lnDesWa}{49.11}
\newcommand{\lnGenMaxGain}{8.94}
\newcommand{\lnGenMinGain}{6.53}
\newcommand{\lnGenNFurther}{six}
\renewcommand{\lnGenNFurther}{four}
\providecommand{\lnAlwEnl}{96.5}
\providecommand{\lnArbLensHi}{85}
\providecommand{\lnArbLensLo}{19}
\providecommand{\lnArbLzHi}{84}
\providecommand{\lnArbLzLo}{28}
\providecommand{\lnSraSinkAHi}{60}
\providecommand{\lnSraSinkALo}{11}
\providecommand{\lnSraSinkN}{1{,}950}
\providecommand{\lnSraSinkRelHi}{3.1}
\providecommand{\lnGenNFurther}{}\renewcommand{\lnGenNFurther}{five}
\providecommand{\lnGenMinGain}{}\renewcommand{\lnGenMinGain}{3.77}
\providecommand{\lnGenMaxGain}{}\renewcommand{\lnGenMaxGain}{9.89}
\providecommand{\lnAccMMEOv}{}\renewcommand{\lnAccMMEOv}{52.33}
\providecommand{\lnDesWa}{}\renewcommand{\lnDesWa}{49.10}
\providecommand{\trdXLRSGeoEyes}{}\renewcommand{\trdXLRSGeoEyes}{11.78}
\providecommand{\trdXLRSQwen}{}\renewcommand{\trdXLRSQwen}{22.69}
\providecommand{\trMMEGeoZero}{}\renewcommand{\trMMEGeoZero}{58.29}
\providecommand{\trEvTokMed}{}\renewcommand{\trEvTokMed}{33}
\providecommand{\trEvTokShare}{}\renewcommand{\trEvTokShare}{0.8}
\providecommand{\trZoXOPAbs}{}\renewcommand{\trZoXOPAbs}{28.7}
\providecommand{\trZoMPosAbs}{}\renewcommand{\trZoMPosAbs}{12.3}
\providecommand{\trMeanOurs}{}\renewcommand{\trMeanOurs}{55.47}
\renewcommand{\lnFinXLRS}{61.53}
\renewcommand{\trdXLRSQwen}{16.27}
\renewcommand{\trdXLRSGeoEyes}{5.36}
\renewcommand{\lnMeanWmZr}{53.44}
\renewcommand{\lnMeanfinal}{53.87}
\renewcommand{\trMeanOurs}{53.87}
\renewcommand{\lnMeanlensonly}{49.10}
\renewcommand{\lnMeanlzonly}{53.68}
\renewcommand{\trZoXOPAbs}{27.8}
\renewcommand{\lnGenMinGain}{2.79}
\renewcommand{\lnGenMaxGain}{7.56}

\usepackage{flushend}
\makeatletter
\renewcommand\lcd@maketitle{%
  \begingroup
  \hsize\textwidth \linewidth\hsize
  \parindent\z@ \parskip\z@
  \def\and{\unskip, }%
  \let\thanks\@gobble
  {\Titlefont\rightskip\z@skip\@rightskip\z@skip\parfillskip\z@ \@plus 1fil\relax\leavevmode\vrule \@width\z@ \@height 0.72em\relax\@title\par}%
  \vskip 9\p@
  {\Authorfont\lcd@printauthors\par}%
  \vskip 5\p@
  {\addressfont\color{lcdmuted}\lcd@printaffils\vskip 3\p@\lcd@printnotes}%
  \vskip 12\p@
  \lcd@absgive 8\p@
  \lcd@printabstract
  \endgroup
  \vskip 12\p@ \@plus 3\p@ \@minus 3\p@}
\renewcommand\lcd@foot{\footerfont\hfil\thepage\hfil}
\def\sectionfont{\normalfont\rmfamily\bfseries\lcd@fs{13.6}{17}\boldmath}
\def\subsectionfont{\normalfont\rmfamily\bfseries\lcd@fs{11.2}{14.6}\boldmath}
\@secpenalty=\z@
\@clubpenalty=\clubpenalty
\renewcommand\section{\@startsection{section}{1}{\z@}{-14\p@ \@plus -3\p@ \@minus -2\p@}{4\p@}{\sectionfont}}
\renewcommand\subsection{\@startsection{subsection}{2}{\z@}{-10\p@ \@plus -3\p@ \@minus -2\p@}{3\p@}{\subsectionfont}}
\def\ps@lcdfirst{%
  \let\@mkboth\@gobbletwo
  \def\@oddhead{\lcd@masthead}\let\@evenhead\@oddhead
  \def\@oddfoot{\footerfont\hfil\thepage\hfil}\let\@evenfoot\@oddfoot}
\makeatother
\makeatletter
\newcommand{\supptoc}{{%
  \renewcommand*\l@section[2]{%
    \ifnum \c@tocdepth >\z@
      \addpenalty\@secpenalty
      \addvspace{1.0em \@plus\p@}%
      \setlength\@tempdima{2.0em}%
      \begingroup
        \parindent \z@ \rightskip \@pnumwidth
        \parfillskip -\@pnumwidth
        \leavevmode \bfseries
        \advance\leftskip\@tempdima
        \hskip -\leftskip
        ##1\nobreak\hfil
        \nobreak\hb@xt@\@pnumwidth{\hss ##2\kern-\p@\kern\p@}\par
      \endgroup
    \fi}%
  \renewcommand*\l@subsection{\@dottedtocline{2}{2.0em}{2.6em}}%
  \setcounter{tocdepth}{2}\small\tableofcontents}}
\makeatother

\begin{document}

\title[GeoFocus]{GeoFocus: Reallocating Visual Tokens to Where MLLMs Look for Training-Free Ultra-High-Resolution Remote Sensing VQA}

\author[1]{\fnm{Yuzeng} \sur{Chen}}\email{yzch1998@gmail.com}
\author[1,2]{\fnm{Pengyu} \sur{Dai}}
\author[1]{\fnm{Junjue} \sur{Wang}}
\author[2]{\fnm{Hongruixuan} \sur{Chen}}
\author[2]{\fnm{Jian} \sur{Song}}
\author[2]{\fnm{Junshi} \sur{Xia}}
\author[1,2]{\fnm{Naoto} \sur{Yokoya}}\email{yokoya@k.u-tokyo.ac.jp}

\affil[1]{\orgdiv{Graduate School of Frontier Sciences}, \orgname{The University of Tokyo}, \orgaddress{\city{Kashiwa}, \postcode{277-8561}, \state{Chiba}, \country{Japan}}}

\affil[2]{\orgdiv{RIKEN Center for Advanced Intelligence Project (AIP)}, \orgname{RIKEN}, \orgaddress{\city{Chūō-ku}, \postcode{103-0027}, \state{Tokyo}, \country{Japan}}}

\logo[height=7.6mm]{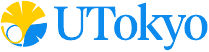}
\logo[height=10.4mm]{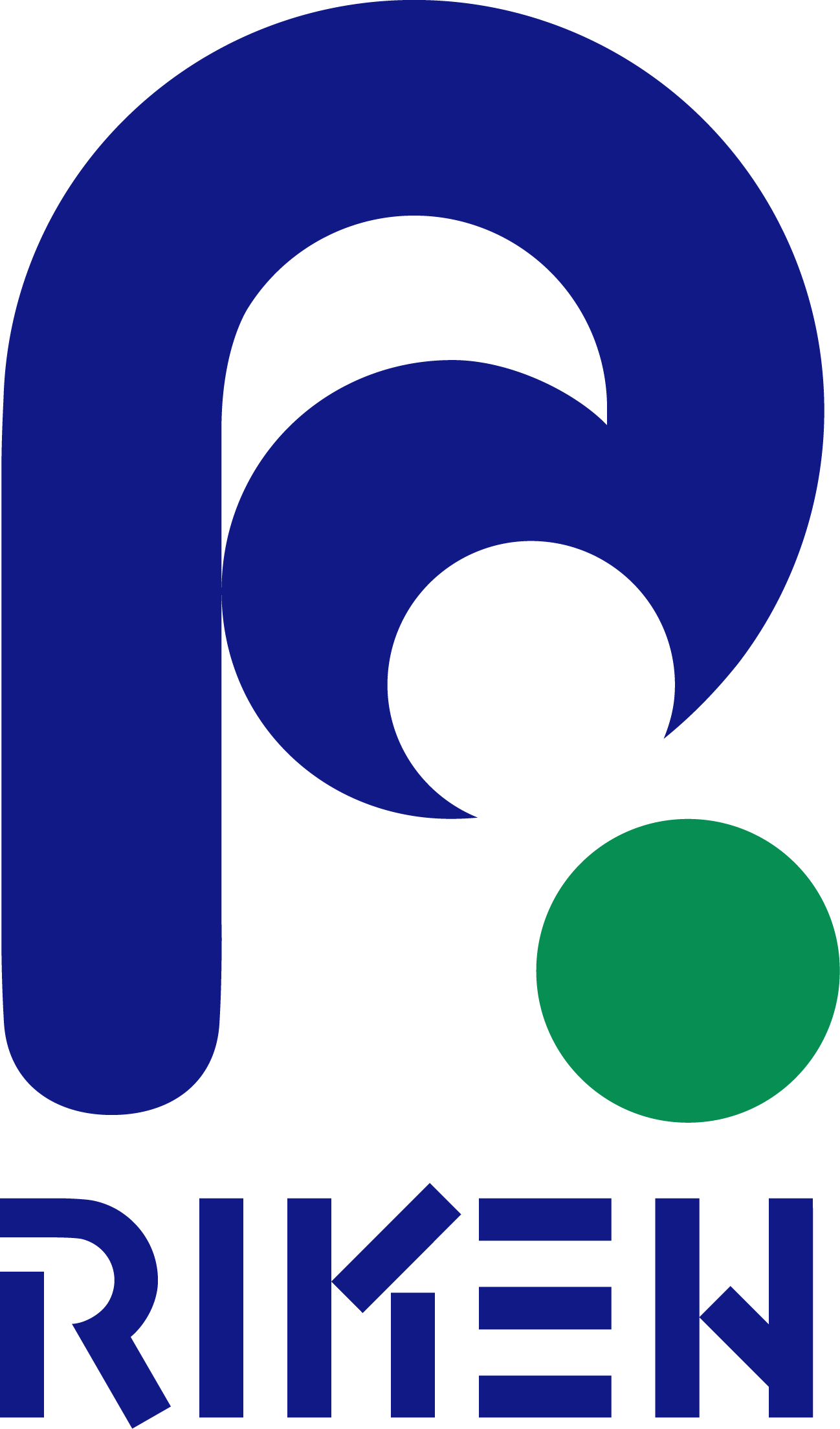}

\abstract{For multimodal large language models (MLLMs), visual question answering on ultra-high-resolution (UHR) remote sensing images is a challenge not only of resolution but also of how a fixed token budget is allocated, as resizing leaves only a few tokens for tiny evidence and a crop drops the scene around it.
A pilot study suggests that the MLLM already knows much of where the evidence lies, yet attention sinks mask this signal, as raw attention peaks in the evidence for only $\lnPtHoRawAvg\%$ of held-out questions against $\lnPtHoRelAvg\%$ for relative attention.
Inspired by human perception, which resolves fine detail where the eye fixates while peripheral vision keeps the surrounding scene in view, this work presents an Attention-Guided \textbf{Geo}spatial \textbf{Focus}ing framework (\textbf{\method}), which reallocates the token budget toward where the model looks.
In \method, sink-suppressed relative attention divides the question attention by its question-independent default and averages the middle layers into a fixation map of where the model looks. Context-preserving focus warping then gives the fixated regions more of the same budget through a continuous warp that keeps the whole scene in view and its objects in order, and scene-anchored native zoom anchors native detail to its place in this focused view, with confidence arbitrating between their answers. Spending a fixed budget where the model looks, \method resolves small evidence in fine detail while keeping its geospatial context.
Training-free and plug-and-play, \method achieves leading average accuracy among the compared methods on four UHR remote sensing benchmarks and improves a variety of MLLMs.
\CodeSentence
}

\maketitle
\addtocontents{toc}{\protect\setcounter{tocdepth}{-1}}

\section{Introduction}\label{sec:intro}

\begin{figure}[t]
\centering
\includegraphics[width=\linewidth]{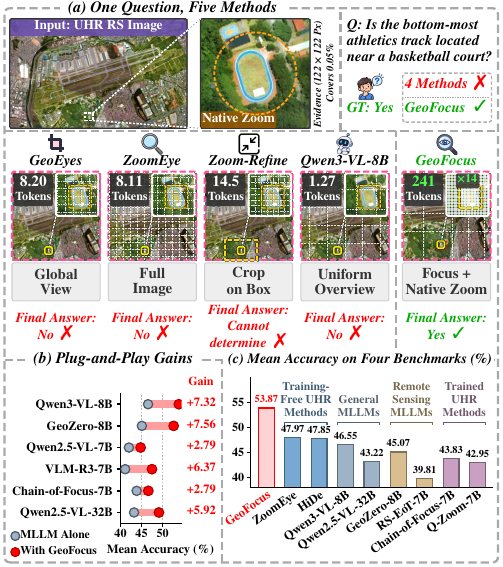}
\caption{(a) An ultra-high-resolution (UHR) remote sensing visual question answering (VQA) example from LRS-GRO, (b) gains of \method on six MLLMs, and (c) mean accuracy on four UHR benchmarks. Each tile in (a) shows the evidence (yellow) at the resolution of the method with its token grid and count. The other four methods give the evidence at most $14.5$ tokens. \method locates the track and reallocates tokens to it, from $1.27$ to $241$.}
\label{fig:teaser}
\vspace{-3pt}
\end{figure}

Multimodal large language models (MLLMs)~\cite{gpt4o,gemini25,qwen25vl,qwen3vl} and their remote sensing variants~\cite{geochat,earthgpt,earthdial,geozero} are increasingly applied to ultra-high-resolution (UHR) remote sensing visual question answering (VQA), as benchmarked by LRS-GRO~\cite{zoomearth}, MME-RealWorld~\cite{mmerealworld}, LRS-VQA~\cite{lrsvqa}, and XLRS-Bench~\cite{xlrsbench}.
The evidence in such questions is often tiny, such as an athletics track covering $0.05\%$ of a $6{,}928\times4{,}278$-pixel image (\cref{fig:teaser}), so the difficulty may lie as much in how a fixed budget of visual tokens is allocated as in resolution.
Resized uniformly into this budget, the image leaves only a few tokens for the evidence, while a crop restores its detail but cuts it out of its scene.
A key challenge is thus how to allocate the budget so that the evidence is resolved in fine detail while its surrounding scene stays in view.
Existing methods fall into two categories.
Methods of the first category fit more of the image into the budget, through \emph{dynamic resolution and tiling}~\cite{qwen2vl,llavaov} or \emph{token pruning and patch retrieval} as in GeoLLaVA-8K~\cite{geollava8k}, UHR-BAT~\cite{uhrbat}, DualComp~\cite{dualcomp}, Coarse-to-Fine~\cite{lrsvqa}, and ImageRAG~\cite{imagerag}.
The second category inspects the evidence closely through three paradigms, from \emph{zoom by training}, which teaches the MLLM to crop or call tools in DeepEyes~\cite{deepeyes}, Chain-of-Focus~\cite{chainoffocus}, ZoomEarth~\cite{zoomearth}, GeoEyes~\cite{geoeyes}, and GeoLens~\cite{geolens}, to \emph{zoom by cropping} with a pre-trained MLLM in ViCrop~\cite{vicrop}, ZoomEye~\cite{zoomeye}, and ZoomSearch~\cite{zoomsearch}, and further to \emph{zoom by warping}, which enlarges the evidence within the scene in AttWarp~\cite{attwarp}.
Under a fixed budget, pruned tokens and crops may lose the context of small evidence, trained zooming is tied to its backbone, and raw-attention warps may magnify it coarsely, as raw attention often peaks away from it.

\begin{figure*}[t]
\centering
\includegraphics[width=\linewidth]{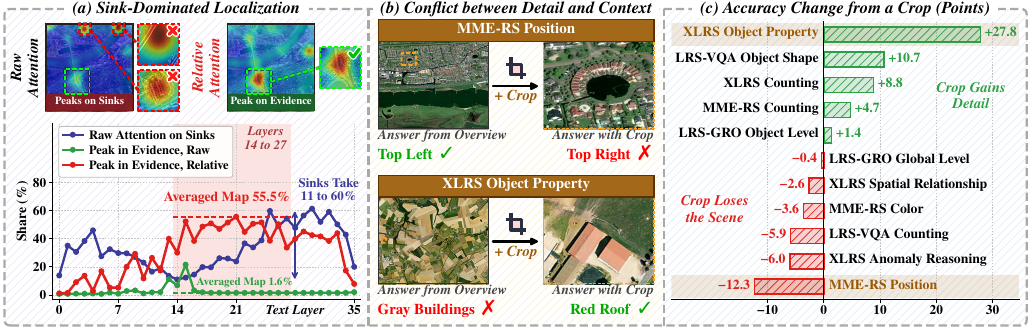}
\caption{Two challenges, (a) sinks mask evidence that relative attention reveals, and (b, c) a crop gains detail but loses the scene.}
\label{fig:observations}
\end{figure*}

\label{sec:observations}These shortcomings point to two challenges (\cref{fig:observations}).
First, \emph{sink-dominated localization} hides where the model looks.
As softmax attention sums to one, MLLMs tend to deposit much of it on a few sink tokens largely regardless of the question~\cite{attnsink,visualsink}, and on LRS-GRO these sinks, about $1\%$ of the visual tokens, absorb about $\lnSraSinkALo$ to $\lnSraSinkAHi\%$ of the question attention in the middle layers.
Raw attention peaks in the evidence for $\lnPtHoRawAvg\%$ of held-out LRS-GRO questions, but for $\lnPtHoRelAvg\%$ when read relative to its default under a generic prompt, so the model seems to know much of where to look while the sinks mask it.
Second, the \emph{conflict between detail and context} appears to arise as a fixed budget spent uniformly trades the whole scene against the evidence in full detail.
A crop trades context for detail, lowering position accuracy on MME-RealWorld-RS (MME-RS) by $\trZoMPosAbs$ points while raising object-property accuracy on XLRS-Bench (XLRS) by $\trZoXOPAbs$.

Motivated by these findings, this work presents an Attention-Guided \textbf{Geo}spatial \textbf{Focus}ing framework (\textbf{\method}), which locates the evidence through the sink-suppressed attention of the MLLM itself and reallocates the token budget toward it within the scene, addressing both challenges (\cref{fig:pipeline}).
Akin to human perception, \method resolves where the model fixates in fine detail while keeping the scene in view, and reshaping what the model sees keeps it training-free and plug-and-play.
Sink-suppressed relative attention (SRA) reveals where the model looks, context-preserving focus warping (CFW) gives attended regions more tokens within the scene, and scene-anchored native zoom (SNZ) anchors a native view of the located region to the focused view and arbitrates the answers.

The main contributions are summarized as follows.
\begin{itemize}[leftmargin=*,itemsep=1pt,topsep=2pt]
\item We analyze UHR remote sensing VQA under a fixed token budget, showing that attention sinks hide where the model looks, which relative attention reveals much more often, and suggesting that the conflict between detail and context arises from uniform allocation.
\item \method, a training-free attention-guided geospatial focusing framework for UHR remote sensing VQA, is proposed to steer the token budget toward where the MLLM fixates while keeping the whole scene. Within it, SRA suppresses sinks by dividing question attention by its default, CFW grants the fixated regions more tokens under the same budget, and SNZ anchors a native view to the focused view with confidence arbitration.
\item Leading average accuracy among the compared general, remote sensing, and UHR methods is achieved on LRS-GRO, MME-RealWorld-RS, LRS-VQA, and XLRS-Bench, and the plug-and-play design further improves diverse MLLMs that differ in size, training, and domain, including remote sensing and zoom-trained ones.
\end{itemize}

\section{Related Work}\label{sec:related}

\subsection{UHR Remote Sensing VQA}
Remote sensing VQA has moved from image patches in RSVQA~\cite{rsvqa} and HRVQA~\cite{hrvqa} to UHR scenes in LRS-GRO~\cite{zoomearth}, MME-RealWorld~\cite{mmerealworld}, LRS-VQA~\cite{lrsvqa}, and XLRS-Bench~\cite{xlrsbench}, and MLLMs have followed it along two lines.
Domain adaptation tunes general models on remote sensing imagery, as in GeoChat~\cite{geochat}, EarthGPT~\cite{earthgpt}, and others~\cite{lhrsbot,skysensegpt,earthdial}, or toward geospatial reasoning, as in GeoZero~\cite{geozero}, GeoSolver~\cite{geosolver}, and others~\cite{geor1,remotereasoner,rseot}.
Resolution adaptation fits large images into the model by dynamic resolution and tiling~\cite{qwen2vl,llavaov}, learned resolution adjustment in GeoMag~\cite{geomag}, token compression and tile selection, as in GeoLLaVA-8K~\cite{geollava8k}, Coarse-to-Fine~\cite{lrsvqa}, and others~\cite{uhrbat,dualcomp,imagerag}, or a compact set of evidence regions in WeaveEarth~\cite{weaveearth}.
In contrast, tokens can be reallocated by where the model itself looks, keeping the whole scene.

\subsection{Zooming into UHR Images}
Zoom by training learns to search and crop on natural images~\cite{vstar,deepeyes,chainoffocus,vlmr3} and on remote sensing images in ZoomEarth~\cite{zoomearth} and GeoEyes~\cite{geoeyes}, and GeoLens~\cite{geolens} trains several visual tools.
Zoom by cropping locates the evidence with the pre-trained model by attention~\cite{vicrop,hide}, by a predicted region~\cite{textcot,ecp,zoomrefine}, by search~\cite{zoomeye,zoomsearch}, or by progressively selected support regions~\cite{uhrmicro}, and answers from crops.
Zoom by warping enlarges the evidence within the scene, by raw attention in AttWarp~\cite{attwarp}, akin to learned and foveated sampling~\cite{learningtozoom,fovea}.
Raw attention can concentrate on sink tokens, so a warp that follows it may magnify the background. Further, when sink-suppressed attention sets row and column shares, tokens can be allocated continuously, with native detail anchored within the focused view.

\subsection{Attention Sinks and Relative Attention}\label{sec:relattn}
Attention sinks absorb much of the attention regardless of the input, in language models~\cite{attnsink} and MLLMs~\cite{visualsink}, while FastV~\cite{fastv} prunes the visual tokens that raw attention neglects.
ViCrop~\cite{vicrop} and RADAR~\cite{radar} divide out generic-prompt attention, and RADAR aggregates it over layers, yet both reduce the map to a box whose crop separates the evidence from its scene. Seeing but Not Believing~\cite{seeingbelieving} shows that deep-layer attention points to the evidence even for wrong answers, and Thinking-Once~\cite{thinkingonce} routes evidence at intermediate layers.
Attention steering changes what the model attends to or decodes~\cite{pai,vcd,apiprompt,controlmllm}, also for remote sensing in RSHallu~\cite{rshallu}, and visual prompts draw red circles~\cite{redcircle} or Set-of-Mark labels~\cite{setofmark} to point to a region.
Averaged over the middle layers, sink-suppressed question attention can serve as a fixation map that sets the magnification smoothly across the whole scene.

\section{Attention-Guided Geospatial Focusing}\label{sec:method}
This section formulates the allocation of a fixed token budget and motivates the principle of \method (\cref{sec:prelim}), and then presents three stages that address sink-dominated localization and the conflict between detail and context.

\subsection{Preliminary}\label{sec:prelim}
\textbf{Problem Formulation.}
Let $f$ be an MLLM, $I$ a UHR image of size $W\times H$, $q$ a question, and $E\subset I$ its evidence.
The model reads an image of at most $L$ pixels per side as $N=hw$ tokens of $p\times p$ pixels, the visual budget of each view, with $N=4{,}096$ for Qwen3-VL at $L=2{,}048$ and $p=32$.
The overview $O$, which resizes $I$ by $s=L/\max(W,H)$, gives the evidence only $n_O(E)=s^2|E|/p^2$ tokens, a median of $\trEvTokMed$, or $\trEvTokShare\%$ of the budget, on region- and object-level LRS-GRO questions, whereas a crop of $E$ keeps its detail but drops the scene.
Remote sensing sharpens this trade-off, as the overview shrinks its images up to about $13$ times per side, against less than $4$ times for HR-Bench 8K~\cite{dc2} (\cref{sec:supp_domain}).
\method{} thus seeks a view $V=\mathcal W(I)$ that gives $E$ more of the same budget and keeps the objects of the scene in their spatial order:
\begin{equation}
\max_{\mathcal W=\mathcal W_x\times\mathcal W_y}\ n_{V}(E)\quad\text{s.t.}\quad |V|=N,\quad \mathcal W_x',\mathcal W_y'\ge(1-\lambda)\,s,
\label{eq:objective}
\end{equation}
where $n_V(E)$ counts the tokens of $V$ on $E$, $\mathcal W_x$ and $\mathcal W_y$ map columns and rows with slopes $\mathcal W_x'$ and $\mathcal W_y'$, and the focus strength $\lambda\in[0,1)$ keeps every part of the scene ($\lambda=0$ gives $O$).
As $E$ is unknown, the slopes are set from the model's own estimate of where $E$ lies.
For this estimate, the attention $A^{\ell}\in\mathbb R^{h\times w}$ of the question tokens over the visual tokens of $O$ at text layer $\ell$, averaged over heads and question tokens, is approximated as a question-independent default $G^{\ell}$, read at the last token of a generic prompt and carrying the sinks, times the relevance $r^{\ell}$ of each token:
\begin{equation}
A^{\ell}(u)\propto G^{\ell}(u)\,r^{\ell}(u),
\label{eq:model}
\end{equation}
where $u$ indexes the visual tokens and $r^{\ell}(u)$ is the relevance of token $u$ to $q$. A warp guided by $r^{\ell}$ may thus better reflect the evidence, as the sinks of $G^{\ell}$ can dominate the peaks of $A^{\ell}$ for many questions (\cref{fig:observations}(a)).

\subsection{\method}\label{sec:attnlens}
\begin{figure*}[t]
\centering
\includegraphics[width=\textwidth]{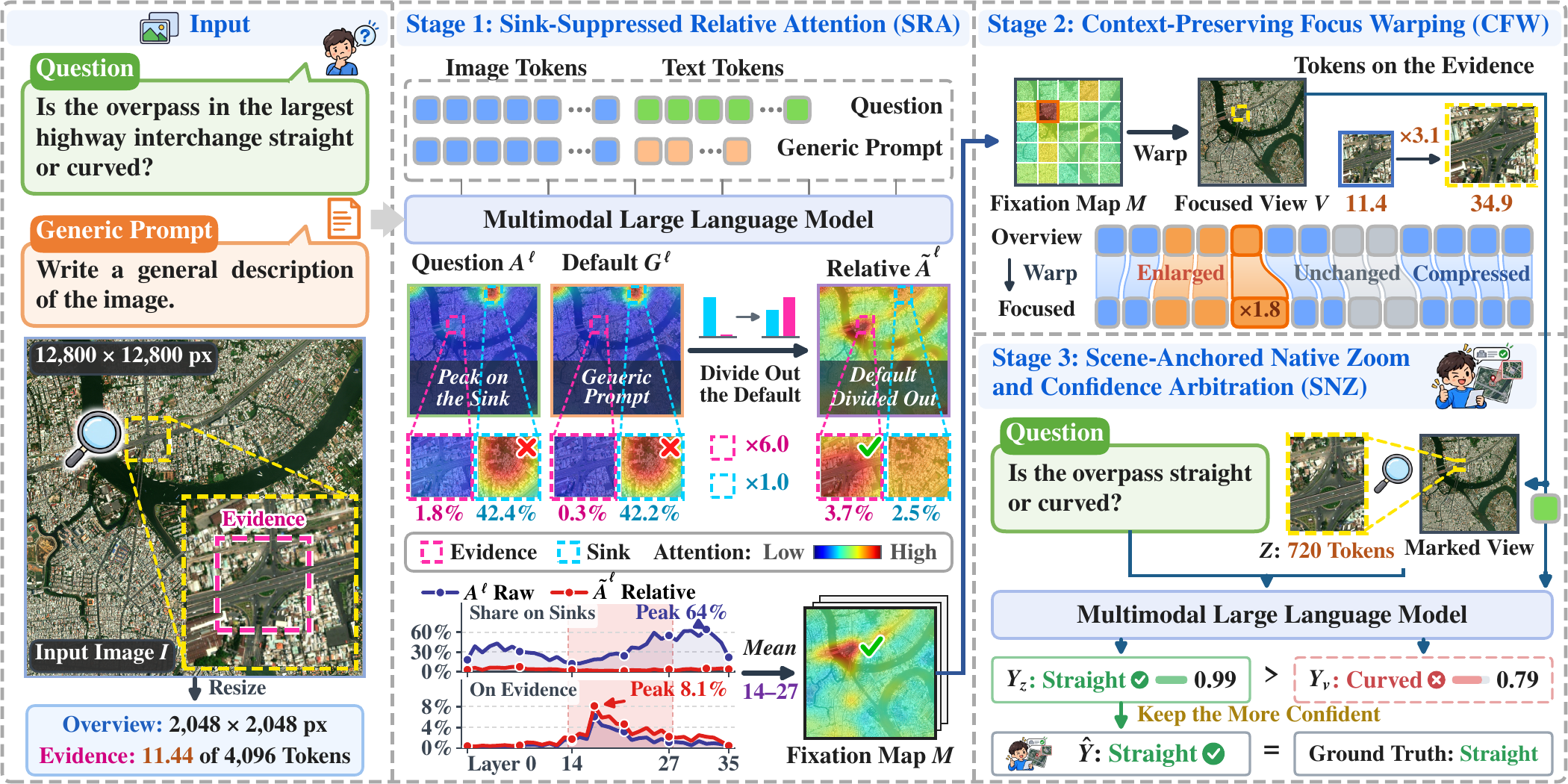}
\caption{Overall framework of \method, illustrated with an LRS-GRO question. In the first pass, SRA divides the question attention by its default and averages it over layers into the fixation map $M$ (Stage~1). In the second pass, CFW warps $I$ by $M$ into the focused view $V$ (Stage~2), and SNZ anchors the native view $Z$ to $V$ and arbitrates their answers by confidence (Stage~3).}
\label{fig:pipeline}
\end{figure*}

Following this principle, \method answers in two passes of the MLLM (\cref{fig:pipeline}).
The first pass locates the evidence by estimating the relevance of \cref{eq:model}, which addresses the first challenge (Stage~1). The second pass addresses the second challenge by reallocating the token budget toward the relevant regions within the scene (Stage~2) and anchoring a native view to the focused view, with confidence arbitrating between their answers (Stage~3).

\textbf{Sink-Suppressed Relative Attention.}\label{sec:sra}
SRA tackles sink-dominated localization by estimating the relevance of \cref{eq:model} as the ratio of the question attention to its default, normalized over the visual tokens, and by averaging it over the middle text layers into the fixation map $M$:
\begin{equation}
\tilde A^{\ell}(u)=\frac{A^{\ell}(u)/\big(G^{\ell}(u)+\epsilon\big)}{\sum_{v}A^{\ell}(v)/\big(G^{\ell}(v)+\epsilon\big)},\qquad
M=\frac{1}{|\mathcal L|}\sum_{\ell\in\mathcal L}\tilde A^{\ell},
\label{eq:sra}
\end{equation}
where $\tilde A^{\ell}$ is the relative attention of layer $\ell$ normalized to sum to one, $\epsilon=10^{-4}$ keeps the division stable, and $\mathcal L=\{14,\dots,27\}$ holds the middle text layers.
The first pass reads $O$ with $q$ once (\cref{alg:attnlens}), which yields the overview answer $Y_0$ and $A^{\ell}$, and $G^{\ell}$ is read once per image and shared by all questions on it.
The division suppresses the sinks, which hold $\lnSraSinkALo$ to $\lnSraSinkAHi\%$ of $A^{\ell}$ in $\mathcal L$ (\cref{fig:observations}(a)).

\textbf{Context-Preserving Focus Warping.}\label{sec:alw}
CFW gains detail while preserving context by approximating \cref{eq:objective}, letting the slope of the warp follow $M$.
Let $m_x(j)=\sum_iM(i,j)$ be the column marginal of $M$, smoothed with a Gaussian of one cell.
The $j$-th column strip of $I$ is resampled to the output interval $[t_{j-1},t_j)$, defined as follows:
\begin{equation}
d_x(j)=\frac{1-\lambda}{w}+\lambda\,m_x(j),\qquad t_j=C_x\sum_{k\le j}d_x(k),
\label{eq:warp}
\end{equation}
where $d_x(j)$ is the share of the output width given to column $j$, $C_x$ is the width of $O$, and the floor $(1-\lambda)/w$ gives every column at least the slope $(1-\lambda)\,s$ required by \cref{eq:objective}. Rows are treated alike.
The focused view $V=\mathrm{CFW}(I;M,\lambda)$ has the size of $O$ and hence the same budget $N$, and it magnifies a column with mass $m_x(j)$ by $w\,d_x(j)$.
With the strips cut from the image at up to $8{,}192$ pixels per side, $V$ shows finer detail than $O$ in the regions that gain tokens, while, within the token budget of $O$, the monotone warp keeps the row and column order of the scene, and the floor keeps every region at no less than $1-\lambda$ times its scale in $O$.

\begin{algorithm}[t]
\caption{\method inference for one question, where a bar marks a view with the region drawn as a box}
\label{alg:attnlens}
\small
\begin{algorithmic}[1]
\REQUIRE MLLM $f$, UHR image $I$, question $q$
\STATE $O\leftarrow$ resize $I$ to long side $L$, prefill $O$ once
\STATE $G^{\ell}\leftarrow$ last-token attention of the generic prompt \hfill\COMMENT{per image}
\STATE $Y_0, A^{\ell}\leftarrow f(O,q)$ \hfill\COMMENT{first pass}
\STATE \textbf{if} $I$ holds several images \textbf{then} \textbf{return} $Y_0$ \hfill\COMMENT{multi-image}
\STATE $M\leftarrow$ \cref{eq:sra} over the middle layers $\ell\in\mathcal L$ \hfill\COMMENT{SRA}
\STATE $\mathbf b\leftarrow$ box generated by $f$ on $O$,\ $q_w\leftarrow q$ with whole-image locating phrases removed
\STATE $V\leftarrow\mathrm{CFW}(I;M,\lambda)$ \hfill\COMMENT{\cref{eq:warp}}
\STATE $Y_v\leftarrow f(V,q)$,\ \ $Y_z\leftarrow f([\bar V,Z(\mathbf b)],q_w)$
\STATE \textbf{return} the more confident of $Y_v$ and $Y_z$ \hfill\COMMENT{\cref{eq:arb}}
\end{algorithmic}
\end{algorithm}

\textbf{Scene-Anchored Native Zoom and Confidence Arbitration.}\label{sec:lz}\label{sec:arb}
A native view can still show one region in more detail than a warp of the same canvas.
SNZ presents the native view $Z$ of a region $\mathbf b$ as part of the focused view, so that it complements the scene (Stage~3 of \cref{fig:pipeline}). It draws $\mathbf b$ as a box at its warped position on $V$, which follows from \cref{eq:warp}, a bar marking such a view as in $\bar V$, and the prompt states that the second image zooms into this box, forming the anchored zoom $[\bar V,Z]$.
The question asked with the native view, $q_w$, removes the position and locating phrases that refer to the whole image.
The anchored zoom thus pairs detail with context in one input, as the native view resolves the located region while the focused view shows where it lies in the scene.
The region $\mathbf b$ is the box the model generates on $O$, and confidence arbitration keeps the answer with the higher mean log-probability:
\begin{equation}
\hat Y=\argmax_{Y\in\{Y_v,\,Y_z\}}\ \frac1{|Y|}\sum_{t=1}^{|Y|}\log f\big(y_t\mid y_{<t},\cdot\big)+\delta\,[Y=Y_v],
\label{eq:arb}
\end{equation}
where $Y_v=f(V,q)$ and $Y_z=f([\bar V,Z],q_w)$ are the answers of the two views, $y_t$ is the $t$-th token of $Y$, and $[Y=Y_v]$ adds the offset $\delta$, set to $0$, to the confidence of $Y_v$.
It is training-free, uses the attention, answers, and token probabilities of the MLLM, and plugs into other open-weight MLLMs, with layers at the same relative depth (\cref{sec:generality}).
Together, the three stages turn a fixed visual budget into an allocation that follows the question. SRA mitigates sink-dominated localization by revealing where the model looks, while CFW and SNZ ease the conflict between detail and context by spending more of the budget there within the whole scene and adding native detail at the located region. Each view keeps the budget of one overview, so the gain appears to come from where the tokens go.

\section{Experiments}\label{sec:experiments}

\begin{table*}[t]
\centering
\fontsize{8}{9.5}\selectfont
\caption{Results on four UHR remote sensing VQA benchmarks (accuracy, \%).}
\label{tab:main}
\setlength{\tabcolsep}{4pt}
\renewcommand{\arraystretch}{1.0}
\sbox0{\setlength{\tabcolsep}{0pt}\begin{tabular}{@{}llccccccccccccccccc@{}}
\toprule
& & & & \multicolumn{4}{c}{LRS-GRO} & \multicolumn{4}{c}{MME-RS} & \multicolumn{4}{c}{LRS-VQA} & \multicolumn{3}{c}{XLRS-Bench} \\
\cmidrule(lr){5-8}\cmidrule(lr){9-12}\cmidrule(lr){13-16}\cmidrule(lr){17-19}
Method & Venue & MS & TF & Global & Region & Object & Avg. & Color & Count & Pos. & Avg. & FAIR & Bridge & STAR & Avg. & Perc. & Reas. & Avg. \\
\midrule
\multicolumn{19}{@{}l}{\textbf{\textit{General MLLMs, Direct Answer}}} \\
IXC-2.5~\cite{ixc25} & arXiv 2024 & 7B & \xmark & 74.14 & 42.25 & 49.61 & 53.74 & 52.43 & 24.80 & 51.55 & 43.07 & 23.24 & 32.11 & 27.41 & 26.80 & 25.76 & 54.57 & 30.06 \\
Qwen2-VL~\cite{qwen2vl} & arXiv 2024 & 7B & \xmark & 75.00 & 44.73 & 50.39 & 54.94 & 59.52 & 25.86 & 61.58 & 49.17 & 23.86 & \rkfour{32.20} & 27.31 & 26.95 & 37.98 & 58.91 & 41.10 \\
Qwen2.5-VL~\cite{qwen25vl} & arXiv 2025 & 7B & \xmark & 77.41 & 44.34 & 50.90 & 55.69 & 46.77 & 19.09 & 63.96 & 43.47 & 20.16 & 29.94 & 27.28 & 25.46 & 41.79 & 52.17 & 43.34 \\
Qwen2.5-VL~\cite{qwen25vl} & arXiv 2025 & 32B & \xmark & 77.84 & 46.60 & 53.21 & 57.54 & 37.61 & 27.24 & 63.33 & 42.86 & \rkfour{28.61} & 30.04 & 29.78 & 29.46 & 40.11 & \rkfour{59.57} & 43.02 \\
InternVL3~\cite{internvl3} & arXiv 2025 & 8B & \xmark & 75.69 & 44.95 & 49.82 & 54.86 & 62.55 & 18.43 & 60.06 & 47.24 & 22.49 & 31.26 & 27.53 & 26.51 & 37.63 & 57.17 & 40.55 \\
LLaVA-OV-1.5~\cite{llavaov15} & arXiv 2025 & 8B & \xmark & 74.53 & 46.86 & 50.18 & 55.22 & 52.99 & 25.12 & 68.18 & 48.96 & 22.67 & 31.64 & 27.66 & 26.69 & 36.95 & 55.22 & 39.68 \\
\midrule
\multicolumn{19}{@{}l}{\textbf{\textit{Remote Sensing MLLMs}}} \\
SkySenseGPT~\cite{skysensegpt} & arXiv 2024 & 7B & \xmark & 66.71 & 38.50 & 40.10 & 46.09 & 30.36 & 30.18 & 36.12 & 32.24 & 22.23 & 21.85 & 24.58 & 23.46 & 38.13 & 51.09 & 40.06 \\
EarthDial~\cite{earthdial} & CVPR 2025 & 4B & \xmark & 64.43 & 29.27 & 39.45 & 43.02 & 23.35 & 23.65 & 40.57 & 29.24 & 16.59 & 24.67 & 20.63 & 19.96 & 30.53 & 51.96 & 33.73 \\
GeoZero~\cite{geozero} & arXiv 2025 & 8B & \xmark & 65.21 & 41.03 & 50.68 & 51.88 & \rkfour{64.22} & \rkone{37.77} & \rktwo{72.39} & \rktwo{58.29} & 26.10 & 29.47 & 30.61 & 29.05 & 38.82 & 53.91 & 41.07 \\
RemoteReasoner~\cite{remotereasoner} & AAAI 2026 & 7B & \xmark & 59.32 & 30.01 & 28.18 & 36.06 & 47.09 & 15.42 & 58.15 & 40.42 & 11.14 & 17.42 & 15.03 & 14.17 & 40.69 & 53.26 & 42.56 \\
Geo-R1~\cite{geor1} & ICML 2026 & 7B & \xmark & 56.27 & 20.21 & 33.15 & 35.63 & 54.58 & 24.96 & \rkfour{69.77} & 49.97 & 16.95 & 19.21 & 19.33 & 18.57 & 41.11 & 53.48 & 42.95 \\
RS-EoT~\cite{rseot} & CVPR 2026 & 7B & \xmark & 65.68 & 38.89 & 48.26 & 50.22 & 57.45 & 30.67 & 51.63 & 46.71 & 21.04 & 27.78 & 26.08 & 24.76 & 34.92 & 52.39 & 37.53 \\
\midrule
\multicolumn{19}{@{}l}{\textbf{\textit{UHR Methods, Trained}}} \\
Coarse-to-Fine~\cite{lrsvqa} & ICCV 2025 & 7B & \xmark & 71.22 & 35.19 & 36.59 & 44.54 & 42.63 & \rkthree{33.20} & 48.13 & 41.39 & 22.27 & \rkone{35.59} & 26.53 & 26.52 & 30.11 & 53.91 & 33.67 \\
Chain-of-Focus~\cite{chainoffocus} & arXiv 2025 & 7B & \xmark & 69.93 & 43.82 & 50.49 & 53.56 & 59.28 & \rkfour{31.65} & 64.20 & 51.87 & 25.04 & 31.92 & 28.73 & 28.05 & 40.19 & 51.30 & 41.85 \\
VLM-R3~\cite{vlmr3} & NeurIPS 2025 & 7B & \xmark & 77.19 & 40.98 & 51.21 & 55.01 & 45.10 & 23.65 & 58.15 & 42.46 & 20.33 & 30.89 & 26.63 & 25.30 & 38.66 & 58.70 & 41.66 \\
ZoomEarth~\cite{zoomearth} & CVPR 2026 & 3B & \xmark & 66.37 & 43.12 & 51.31 & 52.98 & 53.39 & 29.77 & 55.37 & 46.31 & 18.18 & 25.80 & 22.46 & 21.61 & 30.61 & 52.61 & 33.90 \\
GeoEyes~\cite{geoeyes} & arXiv 2026 & 7B & \xmark & 67.65 & 31.53 & 36.89 & 42.98 & 51.16 & 24.31 & 55.29 & 43.74 & 21.13 & 21.00 & 21.81 & 21.48 & \rktwo{55.34} & \rkone{60.87} & \rktwo{56.17} \\
Q-Zoom~\cite{qzoom} & TPAMI 2026 & 7B & \xmark & \rkfour{78.05} & 45.95 & 52.94 & 57.29 & 53.31 & 25.53 & 55.77 & 45.02 & 22.32 & 30.70 & 27.58 & 26.40 & 41.79 & 50.43 & 43.08 \\
\midrule
\multicolumn{19}{@{}l}{\textbf{\textit{UHR Methods, Training-Free}}} \\
ZoomEye~\cite{zoomeye} & EMNLP 2025 & 8B & \cmark & \rkfour{78.05} & \rkfour{50.96} & \rkthree{56.50} & \rkthree{60.35} & \rktwo{67.57} & 29.77 & 62.85 & \rkthree{53.58} & \rkthree{28.79} & \rkthree{32.67} & \rkfour{32.48} & \rktwo{31.37} & \rkthree{44.16} & \rktwo{60.43} & \rkthree{46.59} \\
ViCrop~\cite{vicrop} & ICLR 2025 & 8B & \cmark & 77.19 & \rktwo{52.09} & 54.17 & 59.18 & 52.43 & 21.94 & 54.97 & 43.29 & \rktwo{29.09} & 31.92 & 32.46 & \rkthree{31.34} & 41.30 & 58.26 & 43.83 \\
Zoom-Refine~\cite{zoomrefine} & arXiv 2025 & 8B & \cmark & 76.68 & \rkthree{51.18} & \rkfour{55.60} & 59.60 & 60.08 & 20.07 & 63.56 & 48.13 & 26.98 & 27.78 & 31.01 & 29.29 & 43.59 & \rkthree{59.78} & 46.01 \\
ZoomSearch~\cite{zoomsearch} & arXiv 2025 & 8B & \cmark & 67.83 & 47.08 & 53.03 & 55.17 & 45.42 & 21.37 & 50.52 & 39.25 & 27.73 & 30.23 & 30.11 & 29.39 & 41.30 & 57.17 & 43.67 \\
HiDe~\cite{hide} & ICML 2026 & 8B & \cmark & \rkthree{78.26} & \rkfour{50.96} & \rktwo{57.01} & \rktwo{60.66} & \rkthree{67.49} & 26.59 & 65.95 & \rkfour{53.56} & 27.33 & 29.57 & \rktwo{33.13} & 30.82 & \rkfour{44.08} & 59.35 & 46.36 \\
AttWarp~\cite{attwarp} & ICLR 2026 & 8B & \cmark & \rkone{78.78} & \rkthree{51.18} & 55.30 & \rkfour{59.94} & 62.23 & 22.76 & \rkthree{70.09} & 51.93 & 27.46 & \rktwo{32.77} & 31.78 & 30.59 & \rkthree{44.16} & 59.35 & \rkfour{46.43} \\
WeaveEarth~\cite{weaveearth} & ACM MM 2026 & 8B & \cmark & 74.70 & 44.08 & 55.30 & 57.29 & 55.22 & 23.25 & 65.39 & 48.15 & 27.86 & 25.14 & \rkone{34.56} & \rkfour{31.12} & 38.78 & 58.26 & 41.69 \\
\midrule
\rowcolor{oursrow} \textbf{\method} & Ours & 8B & \cmark & \rktwo{78.74} & \rkone{52.31} & \rkone{58.28} & \rkone{61.76} & \rkone{70.12} & \rktwo{36.70} & \rkone{73.19} & \rkone{60.19} & \rkone{30.15} & 31.83 & \rkthree{33.08} & \rkone{31.99} & \rkone{61.91} & 59.35 & \rkone{61.53} \\
\bottomrule
\end{tabular}}%
\ifdim\wd0>\linewidth\typeout{CVPRLAYOUT TOO WIDE tab1_main_results_pr}\setlength{\tabcolsep}{0pt}\else\setlength{\tabcolsep}{\dimexpr(\linewidth-\wd0)/36\relax}\typeout{CVPRLAYOUT SPARE tab1_main_results_pr \the\dimexpr\linewidth-\wd0\relax}\fi%
\begin{adjustbox}{max width=\linewidth}
\begin{tabular}{@{}llccccccccccccccccc@{}}
\toprule
& & & & \multicolumn{4}{c}{LRS-GRO} & \multicolumn{4}{c}{MME-RS} & \multicolumn{4}{c}{LRS-VQA} & \multicolumn{3}{c}{XLRS-Bench} \\
\cmidrule(lr){5-8}\cmidrule(lr){9-12}\cmidrule(lr){13-16}\cmidrule(lr){17-19}
Method & Venue & MS & TF & Global & Region & Object & Avg. & Color & Count & Pos. & Avg. & FAIR & Bridge & STAR & Avg. & Perc. & Reas. & Avg. \\
\midrule
\multicolumn{19}{@{}l}{\textbf{\textit{General MLLMs, Direct Answer}}} \\
IXC-2.5~\cite{ixc25} & arXiv 2024 & 7B & \xmark & 74.14 & 42.25 & 49.61 & 53.74 & 52.43 & 24.80 & 51.55 & 43.07 & 23.24 & 32.11 & 27.41 & 26.80 & 25.76 & 54.57 & 30.06 \\
Qwen2-VL~\cite{qwen2vl} & arXiv 2024 & 7B & \xmark & 75.00 & 44.73 & 50.39 & 54.94 & 59.52 & 25.86 & 61.58 & 49.17 & 23.86 & \rkfour{32.20} & 27.31 & 26.95 & 37.98 & 58.91 & 41.10 \\
Qwen2.5-VL~\cite{qwen25vl} & arXiv 2025 & 7B & \xmark & 77.41 & 44.34 & 50.90 & 55.69 & 46.77 & 19.09 & 63.96 & 43.47 & 20.16 & 29.94 & 27.28 & 25.46 & 41.79 & 52.17 & 43.34 \\
Qwen2.5-VL~\cite{qwen25vl} & arXiv 2025 & 32B & \xmark & 77.84 & 46.60 & 53.21 & 57.54 & 37.61 & 27.24 & 63.33 & 42.86 & \rkfour{28.61} & 30.04 & 29.78 & 29.46 & 40.11 & \rkfour{59.57} & 43.02 \\
InternVL3~\cite{internvl3} & arXiv 2025 & 8B & \xmark & 75.69 & 44.95 & 49.82 & 54.86 & 62.55 & 18.43 & 60.06 & 47.24 & 22.49 & 31.26 & 27.53 & 26.51 & 37.63 & 57.17 & 40.55 \\
LLaVA-OV-1.5~\cite{llavaov15} & arXiv 2025 & 8B & \xmark & 74.53 & 46.86 & 50.18 & 55.22 & 52.99 & 25.12 & 68.18 & 48.96 & 22.67 & 31.64 & 27.66 & 26.69 & 36.95 & 55.22 & 39.68 \\
\midrule
\multicolumn{19}{@{}l}{\textbf{\textit{Remote Sensing MLLMs}}} \\
SkySenseGPT~\cite{skysensegpt} & arXiv 2024 & 7B & \xmark & 66.71 & 38.50 & 40.10 & 46.09 & 30.36 & 30.18 & 36.12 & 32.24 & 22.23 & 21.85 & 24.58 & 23.46 & 38.13 & 51.09 & 40.06 \\
EarthDial~\cite{earthdial} & CVPR 2025 & 4B & \xmark & 64.43 & 29.27 & 39.45 & 43.02 & 23.35 & 23.65 & 40.57 & 29.24 & 16.59 & 24.67 & 20.63 & 19.96 & 30.53 & 51.96 & 33.73 \\
GeoZero~\cite{geozero} & arXiv 2025 & 8B & \xmark & 65.21 & 41.03 & 50.68 & 51.88 & \rkfour{64.22} & \rkone{37.77} & \rktwo{72.39} & \rktwo{58.29} & 26.10 & 29.47 & 30.61 & 29.05 & 38.82 & 53.91 & 41.07 \\
RemoteReasoner~\cite{remotereasoner} & AAAI 2026 & 7B & \xmark & 59.32 & 30.01 & 28.18 & 36.06 & 47.09 & 15.42 & 58.15 & 40.42 & 11.14 & 17.42 & 15.03 & 14.17 & 40.69 & 53.26 & 42.56 \\
Geo-R1~\cite{geor1} & ICML 2026 & 7B & \xmark & 56.27 & 20.21 & 33.15 & 35.63 & 54.58 & 24.96 & \rkfour{69.77} & 49.97 & 16.95 & 19.21 & 19.33 & 18.57 & 41.11 & 53.48 & 42.95 \\
RS-EoT~\cite{rseot} & CVPR 2026 & 7B & \xmark & 65.68 & 38.89 & 48.26 & 50.22 & 57.45 & 30.67 & 51.63 & 46.71 & 21.04 & 27.78 & 26.08 & 24.76 & 34.92 & 52.39 & 37.53 \\
\midrule
\multicolumn{19}{@{}l}{\textbf{\textit{UHR Methods, Trained}}} \\
Coarse-to-Fine~\cite{lrsvqa} & ICCV 2025 & 7B & \xmark & 71.22 & 35.19 & 36.59 & 44.54 & 42.63 & \rkthree{33.20} & 48.13 & 41.39 & 22.27 & \rkone{35.59} & 26.53 & 26.52 & 30.11 & 53.91 & 33.67 \\
Chain-of-Focus~\cite{chainoffocus} & arXiv 2025 & 7B & \xmark & 69.93 & 43.82 & 50.49 & 53.56 & 59.28 & \rkfour{31.65} & 64.20 & 51.87 & 25.04 & 31.92 & 28.73 & 28.05 & 40.19 & 51.30 & 41.85 \\
VLM-R3~\cite{vlmr3} & NeurIPS 2025 & 7B & \xmark & 77.19 & 40.98 & 51.21 & 55.01 & 45.10 & 23.65 & 58.15 & 42.46 & 20.33 & 30.89 & 26.63 & 25.30 & 38.66 & 58.70 & 41.66 \\
ZoomEarth~\cite{zoomearth} & CVPR 2026 & 3B & \xmark & 66.37 & 43.12 & 51.31 & 52.98 & 53.39 & 29.77 & 55.37 & 46.31 & 18.18 & 25.80 & 22.46 & 21.61 & 30.61 & 52.61 & 33.90 \\
GeoEyes~\cite{geoeyes} & arXiv 2026 & 7B & \xmark & 67.65 & 31.53 & 36.89 & 42.98 & 51.16 & 24.31 & 55.29 & 43.74 & 21.13 & 21.00 & 21.81 & 21.48 & \rktwo{55.34} & \rkone{60.87} & \rktwo{56.17} \\
Q-Zoom~\cite{qzoom} & TPAMI 2026 & 7B & \xmark & \rkfour{78.05} & 45.95 & 52.94 & 57.29 & 53.31 & 25.53 & 55.77 & 45.02 & 22.32 & 30.70 & 27.58 & 26.40 & 41.79 & 50.43 & 43.08 \\
\midrule
\multicolumn{19}{@{}l}{\textbf{\textit{UHR Methods, Training-Free}}} \\
ZoomEye~\cite{zoomeye} & EMNLP 2025 & 8B & \cmark & \rkfour{78.05} & \rkfour{50.96} & \rkthree{56.50} & \rkthree{60.35} & \rktwo{67.57} & 29.77 & 62.85 & \rkthree{53.58} & \rkthree{28.79} & \rkthree{32.67} & \rkfour{32.48} & \rktwo{31.37} & \rkthree{44.16} & \rktwo{60.43} & \rkthree{46.59} \\
ViCrop~\cite{vicrop} & ICLR 2025 & 8B & \cmark & 77.19 & \rktwo{52.09} & 54.17 & 59.18 & 52.43 & 21.94 & 54.97 & 43.29 & \rktwo{29.09} & 31.92 & 32.46 & \rkthree{31.34} & 41.30 & 58.26 & 43.83 \\
Zoom-Refine~\cite{zoomrefine} & arXiv 2025 & 8B & \cmark & 76.68 & \rkthree{51.18} & \rkfour{55.60} & 59.60 & 60.08 & 20.07 & 63.56 & 48.13 & 26.98 & 27.78 & 31.01 & 29.29 & 43.59 & \rkthree{59.78} & 46.01 \\
ZoomSearch~\cite{zoomsearch} & arXiv 2025 & 8B & \cmark & 67.83 & 47.08 & 53.03 & 55.17 & 45.42 & 21.37 & 50.52 & 39.25 & 27.73 & 30.23 & 30.11 & 29.39 & 41.30 & 57.17 & 43.67 \\
HiDe~\cite{hide} & ICML 2026 & 8B & \cmark & \rkthree{78.26} & \rkfour{50.96} & \rktwo{57.01} & \rktwo{60.66} & \rkthree{67.49} & 26.59 & 65.95 & \rkfour{53.56} & 27.33 & 29.57 & \rktwo{33.13} & 30.82 & \rkfour{44.08} & 59.35 & 46.36 \\
AttWarp~\cite{attwarp} & ICLR 2026 & 8B & \cmark & \rkone{78.78} & \rkthree{51.18} & 55.30 & \rkfour{59.94} & 62.23 & 22.76 & \rkthree{70.09} & 51.93 & 27.46 & \rktwo{32.77} & 31.78 & 30.59 & \rkthree{44.16} & 59.35 & \rkfour{46.43} \\
WeaveEarth~\cite{weaveearth} & ACM MM 2026 & 8B & \cmark & 74.70 & 44.08 & 55.30 & 57.29 & 55.22 & 23.25 & 65.39 & 48.15 & 27.86 & 25.14 & \rkone{34.56} & \rkfour{31.12} & 38.78 & 58.26 & 41.69 \\
\midrule
\rowcolor{oursrow} \textbf{\method} & Ours & 8B & \cmark & \rktwo{78.74} & \rkone{52.31} & \rkone{58.28} & \rkone{61.76} & \rkone{70.12} & \rktwo{36.70} & \rkone{73.19} & \rkone{60.19} & \rkone{30.15} & 31.83 & \rkthree{33.08} & \rkone{31.99} & \rkone{61.91} & 59.35 & \rkone{61.53} \\
\bottomrule
\end{tabular}
\end{adjustbox}
\tablenote{\textwidth}{Averages are weighted by questions. Pos.\ is position on MME-RealWorld-RS (MME-RS), FAIR, Bridge, and STAR are the three subsets of LRS-VQA, and Perc.\ and Reas.\ are the perception and reasoning dimensions of XLRS-Bench. Venue gives where the cited work was published (arXiv for preprints), MS the model size of the MLLM, and TF marks training-free methods. \rklegend{}}
\end{table*}

\subsection{Experimental Setup}\label{sec:protocol}
\label{sec:setup}\label{sec:implementation}\label{sec:rerun}
\textbf{Benchmarks and Metrics.}
Evaluation uses four UHR remote sensing VQA benchmarks with images of $1{,}050$ to $27{,}328$ pixels on the long side, the open-ended LRS-GRO~\cite{zoomearth} ($9{,}734$ questions), the multiple-choice MME-RealWorld-RS~\cite{mmerealworld} (MME-RS, $3{,}738$ questions on color, counting, and position), the open-ended LRS-VQA~\cite{lrsvqa} ($7{,}333$ questions), and the multiple-choice XLRS-Bench~\cite{xlrsbench} (XLRS, $3{,}080$ questions of its lite version).
All methods use official scoring, Avg.\ is the accuracy over all questions, and Mean averages the four benchmarks.

\textbf{Implementation Details.}
\method runs on Qwen3-VL-8B-Instruct~\cite{qwen3vl} with greedy decoding and one configuration for all benchmarks, a $2{,}048$-pixel overview, $\lambda=0.8$, and native views with a long side of $1{,}024$ pixels.
SRA averages layers $14$ to $27$, chosen by the evidence hit rate on held-out questions of the LRS-GRO training split, with $\epsilon=10^{-4}$, and the default attention is read once per image and shared by its questions.
The generated box is padded by a quarter on each side before its native view is read from the full image.
Compared methods follow their official implementations, and all experiments run on A100 GPUs.

\subsection{Quantitative Results}\label{sec:main_results}
As a training-free method, \method leads the compared general, remote sensing, and UHR methods in average accuracy on the four benchmarks (\cref{tab:main}).
Its four-benchmark mean, $53.87$, exceeds that of the training-free ZoomEye~\cite{zoomeye}, the closest compared method in this mean ($47.97$), by $5.90$ points (\cref{fig:teaser}(c)), and its lead holds on both open-ended and multiple-choice benchmarks.

\textbf{LRS-GRO~\cite{zoomearth}.}
\method reaches $\lnFinGRO$, ahead of HiDe~\cite{hide} ($60.66$), ZoomEye, and AttWarp~\cite{attwarp}, the closest three, and $8.78$ points above ZoomEarth~\cite{zoomearth} ($52.98$), proposed with LRS-GRO.
It leads at the region and object levels, whose evidence covers a small part of the image, with $52.31$ and $58.28$, and reaches $78.74$ on global questions, where several zooming methods fall below $70$.
SRA locates such evidence, which holds a median of $\trEvTokMed$ overview tokens, and CFW gives it more tokens within the scene.

\textbf{MME-RealWorld-RS~\cite{mmerealworld}.}
\method reaches $\lnFinMME$, ahead of GeoZero~\cite{geozero} ($\trMMEGeoZero$) and ZoomEye ($53.58$), the closest two.
It leads on color and position ($70.12$ and $73.19$) and reaches $36.70$ on counting, $6.93$ points above the training-free ZoomEye.
Position depends on the surroundings, which a crop may leave out (\cref{fig:observations}(b)), whereas the focused view keeps objects in their relative order.

\textbf{LRS-VQA~\cite{lrsvqa}.}
\method reaches $\lnFinVQA$ in Avg., ahead of ZoomEye, ViCrop, and WeaveEarth~\cite{weaveearth}, the closest three, and $5.47$ points above Coarse-to-Fine~\cite{lrsvqa} ($26.52$), proposed with LRS-VQA.
It is also first on the FAIR subset, $1.06$ points above ViCrop, and in the category-averaged accuracy, $31.15$ against $30.12$ for ZoomEye (\cref{tab:main_lrsvqa}).
On object color and background, which depend on the appearance of small objects, it reaches $56.34$ and $20.82$, likely aided by the anchored native view that reads them in detail.

\textbf{XLRS-Bench~\cite{xlrsbench}.}
\method reaches $\lnFinXLRS$, $\trdXLRSQwen$ points above its backbone (\cref{tab:generality}) and $\trdXLRSGeoEyes$ points above GeoEyes~\cite{geoeyes}, the closest compared method, trained to zoom over several turns.
In perception, $2{,}620$ of the $3{,}080$ questions, it reaches $61.91$, $6.57$ points above GeoEyes and $17.75$ above ZoomEye.
Its object-property evidence covers a median of $0.009\%$ of the image, $0.31$ overview tokens (\cref{sec:supp_domain}), so reallocating tokens and reading it at native resolution appear to help especially on this benchmark.

\begin{figure*}[t]
\centering
\includegraphics[width=\textwidth]{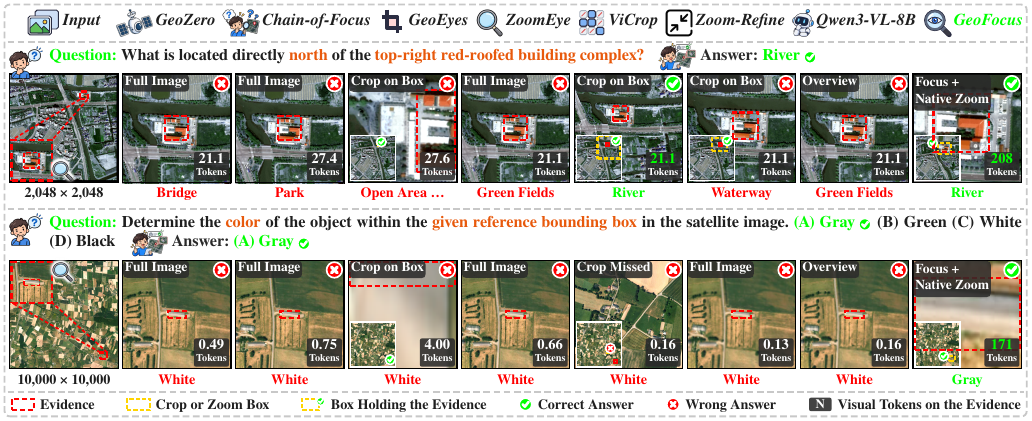}
\caption{Qualitative examples on LRS-GRO (top) and XLRS-Bench (bottom), with the input, views, evidence tokens, and answers.}
\label{fig:qualitative}
\end{figure*}

\subsection{Qualitative Results}\label{sec:qualitative}
\Cref{fig:qualitative} compares the eight methods on an LRS-GRO and an XLRS-Bench question.
On LRS-GRO, compared with the crop of GeoEyes, the anchored zoom gives the evidence about $7.5$ times as many tokens, and the focused view keeps its surroundings, so the river is found.
On XLRS-Bench, reading the object with about $43$ times the tokens of GeoEyes gives the correct gray.
These cases suggest that the evidence needs enough tokens and its place in the scene, which the two views of \method provide together.

\subsection{Ablation Study and Sensitivity Analysis}\label{sec:ablation}\label{sec:lensdesign}
The ablation study varies the fixation map of SRA (\cref{tab:lens_design}) and adds the focused view of CFW and the anchored zoom of SNZ to the overview (\cref{tab:ablation}), and the sensitivity analysis varies the layers and $\lambda$.

\begin{table}[t]
\centering
\caption{Ablation of the fixation map on $V$ alone (accuracy, \%). Each row changes the signal, layers, or $\lambda$ of \method (shaded), Wt.\ weighting by depth, and $\Delta$ is the gain over $O$.}
\label{tab:lens_design}
\definecolor{gaingreen}{RGB}{0,150,0}\definecolor{lossgray}{RGB}{110,110,110}
\scriptsize
\sbox0{\setlength{\tabcolsep}{0pt}\begin{tabular}{@{}lllcccccc@{}}
\toprule
Signal & Layers & $\lambda$ & LRS-GRO & MME-RS & LRS-VQA & XLRS & Mean & $\Delta$ \\
\midrule
\multicolumn{3}{@{}l}{Overview $O$} & 59.14 & 52.33 & 29.47 & 45.26 & 46.55 & -- \\
\midrule
Raw & 14--27 & $0.8$ & 59.11 & 53.56 & 30.10 & 43.64 & 46.60 & \textcolor{gaingreen}{+0.05} \\
Relative & 35 & $0.8$ & 59.52 & 52.57 & 30.60 & 44.64 & 46.83 & \textcolor{gaingreen}{+0.28} \\
Relative & 24--35 & $0.8$ & 60.23 & 58.91 & 30.49 & 45.16 & 48.70 & \textcolor{gaingreen}{+2.15} \\
Relative & 0--35 & $0.8$ & 60.27 & 58.13 & 30.71 & 45.13 & 48.56 & \textcolor{gaingreen}{+2.01} \\
Relative & 14--35, Wt. & $0.8$ & 60.25 & 59.34 & 30.93 & 44.97 & 48.87 & \textcolor{gaingreen}{+2.32} \\
Relative & 14--27 & $0.5$ & 60.33 & 59.39 & 30.52 & 44.77 & 48.75 & \textcolor{gaingreen}{+2.20} \\
Relative & 14--27 & $0.9$ & 59.83 & 59.90 & 30.48 & 45.03 & 48.81 & \textcolor{gaingreen}{+2.26} \\
\midrule
\rowcolor{oursrow} \textbf{Relative} & \textbf{14--27} & $\mathbf{0.8}$ & 60.33 & 59.82 & 30.71 & 45.55 & 49.10 & \textcolor{gaingreen}{\textbf{+2.55}} \\
\bottomrule
\end{tabular}}%
\ifdim\wd0>\linewidth\typeout{CVPRLAYOUT TOO WIDE tab2_fixation_map}\setlength{\tabcolsep}{0pt}\else\setlength{\tabcolsep}{\dimexpr(\linewidth-\wd0)/16\relax}\fi%
\begin{adjustbox}{max width=\linewidth}
\begin{tabular}{@{}lllcccccc@{}}
\toprule
Signal & Layers & $\lambda$ & LRS-GRO & MME-RS & LRS-VQA & XLRS & Mean & $\Delta$ \\
\midrule
\multicolumn{3}{@{}l}{Overview $O$} & 59.14 & 52.33 & 29.47 & 45.26 & 46.55 & -- \\
\midrule
Raw & 14--27 & $0.8$ & 59.11 & 53.56 & 30.10 & 43.64 & 46.60 & \textcolor{gaingreen}{+0.05} \\
Relative & 35 & $0.8$ & 59.52 & 52.57 & 30.60 & 44.64 & 46.83 & \textcolor{gaingreen}{+0.28} \\
Relative & 24--35 & $0.8$ & 60.23 & 58.91 & 30.49 & 45.16 & 48.70 & \textcolor{gaingreen}{+2.15} \\
Relative & 0--35 & $0.8$ & 60.27 & 58.13 & 30.71 & 45.13 & 48.56 & \textcolor{gaingreen}{+2.01} \\
Relative & 14--35, Wt. & $0.8$ & 60.25 & 59.34 & 30.93 & 44.97 & 48.87 & \textcolor{gaingreen}{+2.32} \\
Relative & 14--27 & $0.5$ & 60.33 & 59.39 & 30.52 & 44.77 & 48.75 & \textcolor{gaingreen}{+2.20} \\
Relative & 14--27 & $0.9$ & 59.83 & 59.90 & 30.48 & 45.03 & 48.81 & \textcolor{gaingreen}{+2.26} \\
\midrule
\rowcolor{oursrow} \textbf{Relative} & \textbf{14--27} & $\mathbf{0.8}$ & 60.33 & 59.82 & 30.71 & 45.55 & 49.10 & \textcolor{gaingreen}{\textbf{+2.55}} \\
\bottomrule
\end{tabular}
\end{adjustbox}
\end{table}

\begin{figure}[t]
\centering
\includegraphics[width=\linewidth]{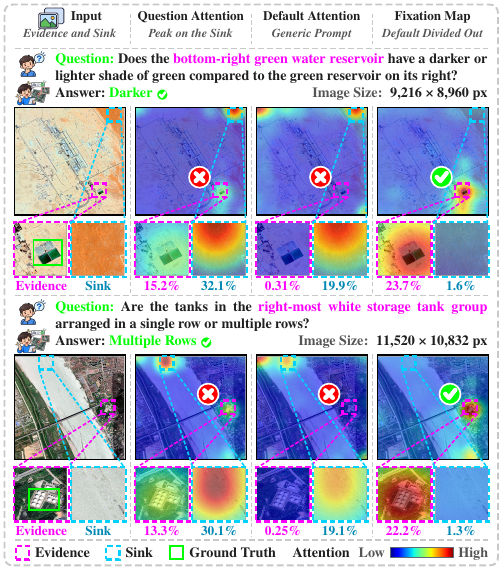}
\caption{SRA on two LRS-GRO questions, with the evidence and sink windows enlarged below each map. The question attention $A$ and the default $G$ peak on the sink ($\times$), while dividing the default out moves the peak onto the evidence ($\checkmark$).}
\label{fig:sra_examples}
\end{figure}

\textbf{Effect of Sink-Suppressed Relative Attention.}
Varying the map that drives the warp, with answers from the focused view alone, tests the first challenge.
Raw attention and the relative map of the last layer stay near the accuracy of the overview (\cref{tab:lens_design}), whereas the relative map of layers $14$--$27$ reaches $\lnDesWa$.
Both suppressing the sinks, as \cref{fig:sra_examples} illustrates, and reading the middle layers of the language model appear to matter.
With the box, native view, question, and arbitration held fixed, the focused view raises the mean from $51.54$ with the overview to $53.09$ (\cref{tab:ablation}), so the fixation map adds to the box in finding the evidence.

\begin{table}[t]
\centering
\caption{Ablation of views (accuracy, \%) with no, plain, or anchored native view $Z$, enlarged $O$ at $2.25\times$ tokens, Arb.\ keeping the likelier one, and $Z$ asked with $q_w$. $\Delta$ is the gain over $O$.}
\label{tab:ablation}
\definecolor{gaingreen}{RGB}{0,150,0}
\scriptsize
\sbox0{\setlength{\tabcolsep}{0pt}\begin{tabular}{@{}llcccccc@{}}
\toprule
Scene & Native View $Z$ & LRS-GRO & MME-RS & LRS-VQA & XLRS & Mean & $\Delta$ \\
\midrule
\multirow{4}{*}{Overview $O$} & None & 59.14 & 52.33 & 29.47 & 45.26 & 46.55 & -- \\
 & Plain & 60.31 & 48.50 & 30.51 & 60.26 & 49.90 & \textcolor{gaingreen}{+3.35} \\
 & Anchored & 60.51 & 53.45 & 30.71 & 63.31 & 52.00 & \textcolor{gaingreen}{+5.45} \\
 & Anchored, Arb. & 60.77 & 54.15 & 30.79 & 60.45 & 51.54 & \textcolor{gaingreen}{+4.99} \\
\midrule
Enlarged $O$ & None & 59.24 & 55.54 & 29.54 & 46.66 & 47.75 & \textcolor{gaingreen}{+1.20} \\
\midrule
\multirow{4}{*}{Focused $V$} & None & 60.33 & 59.82 & 30.71 & 45.55 & 49.10 & \textcolor{gaingreen}{+2.55} \\
 & Anchored & 60.99 & 57.28 & 31.46 & 64.03 & 53.44 & \textcolor{gaingreen}{+6.89} \\
 & Anchored, $q_w$ & 61.63 & 57.20 & 32.02 & 63.86 & 53.68 & \textcolor{gaingreen}{+7.13} \\
 & Anchored, Arb. & 61.18 & 59.66 & 31.53 & 59.97 & 53.09 & \textcolor{gaingreen}{+6.54} \\
\midrule
\rowcolor{oursrow} \textbf{\method} & \textbf{Ours} & 61.76 & 60.19 & 31.99 & 61.53 & 53.87 & \textcolor{gaingreen}{\textbf{+7.32}} \\
\bottomrule
\end{tabular}}%
\ifdim\wd0>\linewidth\typeout{CVPRLAYOUT TOO WIDE tab3_view_ablation}\setlength{\tabcolsep}{0pt}\else\setlength{\tabcolsep}{\dimexpr(\linewidth-\wd0)/14\relax}\fi%
\begin{adjustbox}{max width=\linewidth}
\begin{tabular}{@{}llcccccc@{}}
\toprule
Scene & Native View $Z$ & LRS-GRO & MME-RS & LRS-VQA & XLRS & Mean & $\Delta$ \\
\midrule
\multirow{4}{*}{Overview $O$} & None & 59.14 & 52.33 & 29.47 & 45.26 & 46.55 & -- \\
 & Plain & 60.31 & 48.50 & 30.51 & 60.26 & 49.90 & \textcolor{gaingreen}{+3.35} \\
 & Anchored & 60.51 & 53.45 & 30.71 & 63.31 & 52.00 & \textcolor{gaingreen}{+5.45} \\
 & Anchored, Arb. & 60.77 & 54.15 & 30.79 & 60.45 & 51.54 & \textcolor{gaingreen}{+4.99} \\
\midrule
Enlarged $O$ & None & 59.24 & 55.54 & 29.54 & 46.66 & 47.75 & \textcolor{gaingreen}{+1.20} \\
\midrule
\multirow{4}{*}{Focused $V$} & None & 60.33 & 59.82 & 30.71 & 45.55 & 49.10 & \textcolor{gaingreen}{+2.55} \\
 & Anchored & 60.99 & 57.28 & 31.46 & 64.03 & 53.44 & \textcolor{gaingreen}{+6.89} \\
 & Anchored, $q_w$ & 61.63 & 57.20 & 32.02 & 63.86 & 53.68 & \textcolor{gaingreen}{+7.13} \\
 & Anchored, Arb. & 61.18 & 59.66 & 31.53 & 59.97 & 53.09 & \textcolor{gaingreen}{+6.54} \\
\midrule
\rowcolor{oursrow} \textbf{\method} & \textbf{Ours} & 61.76 & 60.19 & 31.99 & 61.53 & 53.87 & \textcolor{gaingreen}{\textbf{+7.32}} \\
\bottomrule
\end{tabular}
\end{adjustbox}
\vspace{-3pt}
\end{table}

\textbf{Effect of Context-Preserving Focus Warping.}
The second challenge is examined with the focused view alone (\cref{tab:ablation}).
With the budget of $O$, it raises the mean by $2.55$ points, more than the enlarged overview with $2.25$ times the tokens ($+1.20$).
On MME-RealWorld-RS, whose questions need both detail and scene, $V$ alone reaches $\lnAccMMEWa$, above $O$ ($\lnAccMMEOv$) and the plain crop $[O,Z]$ ($\lnAccMMEC$).
Reallocating the budget thus appears to help more than enlarging it, adding detail while keeping the scene in view.

\textbf{Effect of Scene-Anchored Native Zoom.}
Scene anchoring ties the native view to its place in the scene by marking its region (Stage~3 of \cref{fig:pipeline}).
Anchoring the native view on the overview, $[\bar O,Z]$, improves on the plain crop $[O,Z]$ on all benchmarks, and anchoring it on the focused view, $[\bar V,Z]$, raises the mean to $\lnMeanWmZr$.
Asking the anchored zoom with $q_w$ raises the mean to $53.68$, and arbitrating between the two views raises it further to $\trMeanOurs$, with $2.99$ points on MME-RealWorld-RS.
Replacing any stage with a simpler counterpart, raw attention, the overview, or a detached native view, lowers the mean (\cref{tab:lens_design,tab:ablation}), so the three stages appear to work together.

\textbf{Effect of the Hyper-Parameters.}
Relative maps over other multi-layer spans and focus strengths $\lambda$ of $0.5$ and $0.9$ stay within $0.54$ and $0.35$ points of the chosen setting in mean accuracy (\cref{tab:lens_design}), so one configuration appears to serve all four benchmarks.
Every multi-layer relative map gains more than two points over the overview, and the chosen layers carry over to \lnGenNFurther{} further backbones (\cref{sec:generality}).

\section{Discussion}\label{sec:discussion}

\begin{table}[t]
\centering
\caption{\method on six MLLMs (accuracy, \%). Base is each MLLM's protocol, $+$Crop adds a crop of the generated region to $O$, and subscripts give changes over Base in green and gray.}
\label{tab:generality}
\definecolor{gaingreen}{RGB}{0,150,0}\definecolor{lossgray}{RGB}{110,110,110}
\fontsize{6.6}{8}\selectfont
\setlength{\tabcolsep}{3.4pt}
\sbox0{\setlength{\tabcolsep}{0pt}\begin{tabular}{@{}ll|llll|l@{}}
\toprule
Backbone & Input & LRS-GRO & MME-RS & LRS-VQA & XLRS & Mean \\
\midrule
 & Base & 59.14 & 52.33 & 29.47 & 45.26 & 46.55 \\
 & $+$Crop & 60.31 & 48.50 & 30.51 & 60.26 & 49.90 \\
\cmidrule(l){2-7}
\rowcolor{oursrow}\cellcolor{white}\multirow{-3}{*}{\makecell[l]{Qwen3-VL\\8B}} & \textbf{$+$\method} & 61.76\textsubscript{\textcolor{gaingreen}{\textbf{+2.62}}} & 60.19\textsubscript{\textcolor{gaingreen}{\textbf{+7.86}}} & 31.99\textsubscript{\textcolor{gaingreen}{\textbf{+2.52}}} & 61.53\textsubscript{\textcolor{gaingreen}{\textbf{+16.27}}} & 53.87\textsubscript{\textcolor{gaingreen}{\textbf{+7.32}}} \\
\midrule
 & Base & 51.88 & 58.29 & 29.05 & 41.07 & 45.07 \\
 & $+$Crop & 58.20 & 46.20 & 32.59 & 56.79 & 48.45 \\
\cmidrule(l){2-7}
\rowcolor{oursrow}\cellcolor{white}\multirow{-3}{*}{\makecell[l]{GeoZero\\8B}} & \textbf{$+$\method} & 57.85\textsubscript{\textcolor{gaingreen}{\textbf{+5.97}}} & 59.15\textsubscript{\textcolor{gaingreen}{\textbf{+0.86}}} & 33.30\textsubscript{\textcolor{gaingreen}{\textbf{+4.25}}} & 60.23\textsubscript{\textcolor{gaingreen}{\textbf{+19.16}}} & 52.63\textsubscript{\textcolor{gaingreen}{\textbf{+7.56}}} \\
\midrule
 & Base & 55.69 & 43.47 & 25.46 & 43.34 & 41.99 \\
 & $+$Crop & 55.92 & 35.47 & 24.90 & 45.10 & 40.35 \\
\cmidrule(l){2-7}
\rowcolor{oursrow}\cellcolor{white}\multirow{-3}{*}{\makecell[l]{Qwen2.5-VL\\7B}} & \textbf{$+$\method} & 55.61\textsubscript{\textcolor{lossgray}{$-$0.08}} & 50.62\textsubscript{\textcolor{gaingreen}{\textbf{+7.15}}} & 26.96\textsubscript{\textcolor{gaingreen}{\textbf{+1.50}}} & 45.91\textsubscript{\textcolor{gaingreen}{\textbf{+2.57}}} & 44.78\textsubscript{\textcolor{gaingreen}{\textbf{+2.79}}} \\
\midrule
 & Base & 55.01 & 42.46 & 25.30 & 41.66 & 41.11 \\
 & $+$Crop & 57.42 & 41.71 & 27.96 & 46.88 & 43.49 \\
\cmidrule(l){2-7}
\rowcolor{oursrow}\cellcolor{white}\multirow{-3}{*}{\makecell[l]{VLM-R3\\7B}} & \textbf{$+$\method} & 57.41\textsubscript{\textcolor{gaingreen}{\textbf{+2.40}}} & 54.47\textsubscript{\textcolor{gaingreen}{\textbf{+12.01}}} & 29.61\textsubscript{\textcolor{gaingreen}{\textbf{+4.31}}} & 48.41\textsubscript{\textcolor{gaingreen}{\textbf{+6.75}}} & 47.48\textsubscript{\textcolor{gaingreen}{\textbf{+6.37}}} \\
\midrule
 & Base & 53.56 & 51.87 & 28.05 & 41.85 & 43.83 \\
 & $+$Crop & 57.47 & 40.69 & 27.38 & 46.72 & 43.07 \\
\cmidrule(l){2-7}
\rowcolor{oursrow}\cellcolor{white}\multirow{-3}{*}{\makecell[l]{Chain-of-\\Focus\\7B}} & \textbf{$+$\method} & 57.44\textsubscript{\textcolor{gaingreen}{\textbf{+3.88}}} & 55.14\textsubscript{\textcolor{gaingreen}{\textbf{+3.27}}} & 28.12\textsubscript{\textcolor{gaingreen}{\textbf{+0.07}}} & 45.78\textsubscript{\textcolor{gaingreen}{\textbf{+3.93}}} & 46.62\textsubscript{\textcolor{gaingreen}{\textbf{+2.79}}} \\
\midrule
 & Base & 57.54 & 42.86 & 29.46 & 43.02 & 43.22 \\
 & $+$Crop & 59.08 & 46.17 & 28.84 & 45.26 & 44.84 \\
\cmidrule(l){2-7}
\rowcolor{oursrow}\cellcolor{white}\multirow{-3}{*}{\makecell[l]{Qwen2.5-VL\\32B}} & \textbf{$+$\method} & 60.68\textsubscript{\textcolor{gaingreen}{\textbf{+3.14}}} & 50.05\textsubscript{\textcolor{gaingreen}{\textbf{+7.19}}} & 31.13\textsubscript{\textcolor{gaingreen}{\textbf{+1.67}}} & 54.71\textsubscript{\textcolor{gaingreen}{\textbf{+11.69}}} & 49.14\textsubscript{\textcolor{gaingreen}{\textbf{+5.92}}} \\
\bottomrule
\end{tabular}}%
\ifdim\wd0>\linewidth\typeout{CVPRLAYOUT TOO WIDE tab4_generality}\setlength{\tabcolsep}{0pt}\else\setlength{\tabcolsep}{\dimexpr(\linewidth-\wd0)/12\relax}\fi%
\begin{adjustbox}{max width=\linewidth}
\begin{tabular}{@{}ll|llll|l@{}}
\toprule
Backbone & Input & LRS-GRO & MME-RS & LRS-VQA & XLRS & Mean \\
\midrule
 & Base & 59.14 & 52.33 & 29.47 & 45.26 & 46.55 \\
 & $+$Crop & 60.31 & 48.50 & 30.51 & 60.26 & 49.90 \\
\cmidrule(l){2-7}
\rowcolor{oursrow}\cellcolor{white}\multirow{-3}{*}{\makecell[l]{Qwen3-VL\\8B}} & \textbf{$+$\method} & 61.76\textsubscript{\textcolor{gaingreen}{\textbf{+2.62}}} & 60.19\textsubscript{\textcolor{gaingreen}{\textbf{+7.86}}} & 31.99\textsubscript{\textcolor{gaingreen}{\textbf{+2.52}}} & 61.53\textsubscript{\textcolor{gaingreen}{\textbf{+16.27}}} & 53.87\textsubscript{\textcolor{gaingreen}{\textbf{+7.32}}} \\
\midrule
 & Base & 51.88 & 58.29 & 29.05 & 41.07 & 45.07 \\
 & $+$Crop & 58.20 & 46.20 & 32.59 & 56.79 & 48.45 \\
\cmidrule(l){2-7}
\rowcolor{oursrow}\cellcolor{white}\multirow{-3}{*}{\makecell[l]{GeoZero\\8B}} & \textbf{$+$\method} & 57.85\textsubscript{\textcolor{gaingreen}{\textbf{+5.97}}} & 59.15\textsubscript{\textcolor{gaingreen}{\textbf{+0.86}}} & 33.30\textsubscript{\textcolor{gaingreen}{\textbf{+4.25}}} & 60.23\textsubscript{\textcolor{gaingreen}{\textbf{+19.16}}} & 52.63\textsubscript{\textcolor{gaingreen}{\textbf{+7.56}}} \\
\midrule
 & Base & 55.69 & 43.47 & 25.46 & 43.34 & 41.99 \\
 & $+$Crop & 55.92 & 35.47 & 24.90 & 45.10 & 40.35 \\
\cmidrule(l){2-7}
\rowcolor{oursrow}\cellcolor{white}\multirow{-3}{*}{\makecell[l]{Qwen2.5-VL\\7B}} & \textbf{$+$\method} & 55.61\textsubscript{\textcolor{lossgray}{$-$0.08}} & 50.62\textsubscript{\textcolor{gaingreen}{\textbf{+7.15}}} & 26.96\textsubscript{\textcolor{gaingreen}{\textbf{+1.50}}} & 45.91\textsubscript{\textcolor{gaingreen}{\textbf{+2.57}}} & 44.78\textsubscript{\textcolor{gaingreen}{\textbf{+2.79}}} \\
\midrule
 & Base & 55.01 & 42.46 & 25.30 & 41.66 & 41.11 \\
 & $+$Crop & 57.42 & 41.71 & 27.96 & 46.88 & 43.49 \\
\cmidrule(l){2-7}
\rowcolor{oursrow}\cellcolor{white}\multirow{-3}{*}{\makecell[l]{VLM-R3\\7B}} & \textbf{$+$\method} & 57.41\textsubscript{\textcolor{gaingreen}{\textbf{+2.40}}} & 54.47\textsubscript{\textcolor{gaingreen}{\textbf{+12.01}}} & 29.61\textsubscript{\textcolor{gaingreen}{\textbf{+4.31}}} & 48.41\textsubscript{\textcolor{gaingreen}{\textbf{+6.75}}} & 47.48\textsubscript{\textcolor{gaingreen}{\textbf{+6.37}}} \\
\midrule
 & Base & 53.56 & 51.87 & 28.05 & 41.85 & 43.83 \\
 & $+$Crop & 57.47 & 40.69 & 27.38 & 46.72 & 43.07 \\
\cmidrule(l){2-7}
\rowcolor{oursrow}\cellcolor{white}\multirow{-3}{*}{\makecell[l]{Chain-of-\\Focus\\7B}} & \textbf{$+$\method} & 57.44\textsubscript{\textcolor{gaingreen}{\textbf{+3.88}}} & 55.14\textsubscript{\textcolor{gaingreen}{\textbf{+3.27}}} & 28.12\textsubscript{\textcolor{gaingreen}{\textbf{+0.07}}} & 45.78\textsubscript{\textcolor{gaingreen}{\textbf{+3.93}}} & 46.62\textsubscript{\textcolor{gaingreen}{\textbf{+2.79}}} \\
\midrule
 & Base & 57.54 & 42.86 & 29.46 & 43.02 & 43.22 \\
 & $+$Crop & 59.08 & 46.17 & 28.84 & 45.26 & 44.84 \\
\cmidrule(l){2-7}
\rowcolor{oursrow}\cellcolor{white}\multirow{-3}{*}{\makecell[l]{Qwen2.5-VL\\32B}} & \textbf{$+$\method} & 60.68\textsubscript{\textcolor{gaingreen}{\textbf{+3.14}}} & 50.05\textsubscript{\textcolor{gaingreen}{\textbf{+7.19}}} & 31.13\textsubscript{\textcolor{gaingreen}{\textbf{+1.67}}} & 54.71\textsubscript{\textcolor{gaingreen}{\textbf{+11.69}}} & 49.14\textsubscript{\textcolor{gaingreen}{\textbf{+5.92}}} \\
\bottomrule
\end{tabular}
\end{adjustbox}
\end{table}

\subsection{Generality Across Backbones}\label{sec:generality}\label{sec:supp_gen}
Reshaping the input and reading the attention, answers, and token probabilities of the model, \method transfers as is, with layers at the same relative depth, to \lnGenNFurther{} further backbones of $7$B to $32$B parameters (\cref{tab:generality}).
It raises the mean accuracy of each backbone by $\lnGenMinGain$ to $\lnGenMaxGain$ points (\cref{fig:teaser}(b)).
Within one family the gain grows from $2.79$ points at 7B to $5.92$ at 32B, as a larger model may use detail better.
The gains extend to the remote sensing MLLM GeoZero and to VLM-R3 and Chain-of-Focus, trained to zoom, so zooming and reallocation appear complementary.

\begin{figure}[t]
\centering
\includegraphics[width=\linewidth]{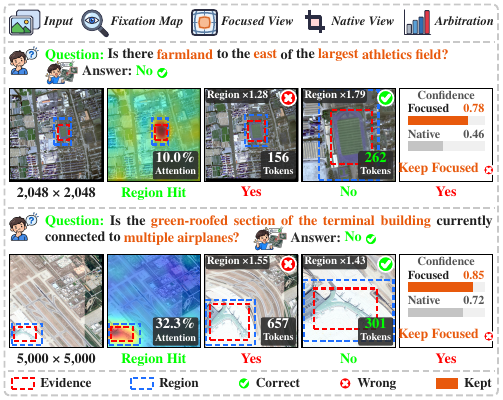}
\caption{Two challenging LRS-GRO cases. \method locates the evidence (red) in its region (blue) and its anchored zoom is correct, while arbitration keeps the more confident focused view.}
\label{fig:failures}
\end{figure}
\subsection{Where the Model Looks}
The first challenge appears to be one of reading what the model already knows.
Raw attention rarely peaks inside the evidence, yet read relative to its default it often does (\cref{fig:observations}(a)).
This signal also varies with depth, strong in the middle layers and weak in the last one, so where the model looks is easier to read inside the network than at its output.
An MLLM thus seems to encode much of where the evidence lies while the sinks mask it.
The same relative depth serves five further backbones (\cref{tab:generality}), so this signal appears shared across MLLMs.

\subsection{Detail Within Context}\label{sec:supp_types}
The second challenge appears to stem from how the budget is spent.
A crop helps most object types but hurts most scene types (\cref{fig:observations}(c)), whereas \method lifts position on MME-RealWorld-RS from $70.72$ with the overview to $73.19$, where the crop gives $58.39$.
Anchoring the native view on the overview also lifts the plain crop above the overview on MME-RealWorld-RS (\cref{tab:ablation}), as the marked region gives the native view back its place in the scene.
Small evidence tends to gain more, up to $36.5$ points on XLRS-Bench (\cref{sec:supp_evsize}), as it receives few tokens in the overview.
Detail and context thus seem to conflict mainly under a uniform allocation, and the two views of \method serve both, the anchored zoom resolving details and the focused view keeping the surrounding scene in view.

\subsection{Current Limitations}\label{sec:limitations}
In the two LRS-GRO cases of \cref{fig:failures}, the two views disagree, and although the evidence is located and the anchored zoom is correct, arbitration keeps the more confident focused view.
Such cases arise at the final choice, after the earlier stages have succeeded, and arbitration still exceeds either view alone in the four-benchmark mean (\cref{tab:ablation}).

\subsection{Future Directions}\label{sec:future}
Calibrating each view's confidence, or favoring the native view when attention gathers in its region, could recover such cases, and $\lambda$ could follow the spread of the fixation map.
Attention could further allocate tokens over space and time in UHR remote sensing video and extend to grounding, change detection, and SAR or spectral imagery.

\section{Conclusion}\label{sec:conclusion}
This work traced UHR remote sensing VQA to how a fixed token budget is allocated, where attention sinks hide where the model looks and uniform allocation trades detail against context, and addressed both with \method, which allocates visual tokens much as human perception does.
SRA reads where the MLLM looks once its sinks are divided out, CFW spends a fixed budget unevenly so the evidence gains detail within the whole scene, and SNZ anchors a native view to the focused view and arbitrates their answers by confidence.
Training-free and plug-and-play, it achieves leading average accuracy among the compared methods on four UHR remote sensing benchmarks and improves various MLLMs of 7B to 32B parameters.
These results suggest that an MLLM already knows much of where to look, and that how a fixed per-view budget is spent can matter as much as its size, a training-free path to perceiving ever larger images of the changing Earth from above.

\subsection*{LLM Usage Statement}
Claude Opus 5.5 assisted with experimental planning, code development and review, literature screening, figure preparation, and manuscript drafting and editing. The authors verified the scientific content and take full responsibility for the work and its conclusions.

\makeatletter
\let\lcd@orig@lbibitem\@lbibitem
\def\@lbibitem[#1]#2{\ifcsname lcdcolbreak@#2\endcsname\newpage\fi\lcd@orig@lbibitem[#1]{#2}}
\clubpenalty=150 \@clubpenalty=150 \widowpenalty=150
\expandafter\def\csname lcdcolbreak@setofmark\endcsname{}
\makeatother
\bibliography{refs}

\clearpage
\twocolumn[{\centering
  {\fontsize{18}{22}\selectfont\bfseries Supplementary Material\par}
  \vspace{6pt}
  {\large\bfseries GeoFocus: Reallocating Visual Tokens to Where MLLMs Look for Training-Free Ultra-High-Resolution Remote Sensing VQA\par}
  \vspace{14pt}}]
\addtocontents{toc}{\protect\setcounter{tocdepth}{2}}

\supptoc

\section{Benchmarks and Evaluation Protocol}
\label{sec:supp_bench}

\begin{table*}[t]
\centering
\caption{Statistics of the four benchmarks, answered by choosing among options (Choice), five on MME-RealWorld-RS and four or two on XLRS-Bench, or by a short open phrase (Open), and ${\geq}\,8{,}000$ is the share of images whose long side is at least $8{,}000$ pixels (px).}
\label{tab:supp_benchmarks}
\fontsize{7.5}{8.8}\selectfont
\setlength{\tabcolsep}{4pt}
\renewcommand{\arraystretch}{1.0}
\sbox0{\setlength{\tabcolsep}{0pt}\begin{tabular}{@{}lllcccccccccc@{}}
\toprule
& & & \multicolumn{2}{c}{Questions} & & & \multicolumn{4}{c}{Long Side (px)} & \multicolumn{2}{c}{Megapixels} \\
\cmidrule(lr){4-5}\cmidrule(lr){8-11}\cmidrule(lr){12-13}
Benchmark & Venue & Answer & Total & Per Image & Images & Categories & Min & Median & Max & ${\geq}\,8{,}000$ (\%) & Median & Mean \\
\midrule
LRS-GRO~\cite{zoomearth} & CVPR 2026 & Open & 9{,}734 & 10.72 & 908 & 3 Levels, 20 Types & 1{,}500 & 4{,}399 & 27{,}328 & 32.05 & 16.00 & 47.51 \\
MME-RealWorld-RS~\cite{mmerealworld} & ICLR 2025 & Choice & 3{,}738 & 2.95 & 1{,}265 & 3 Types & 1{,}050 & 4{,}591 & 11{,}500 & 1.11 & 16.79 & 26.05 \\
LRS-VQA~\cite{lrsvqa} & ICCV 2025 & Open & 7{,}333 & 5.97 & 1{,}228 & 8 Types & 1{,}500 & 4{,}000 & 27{,}328 & 28.83 & 13.17 & 42.99 \\
XLRS-Bench~\cite{xlrsbench} & CVPR 2025 & Choice & 3{,}080 & 2.06 & 1{,}493 & 2 Dimensions & 1{,}408 & 10{,}000 & 11{,}500 & 65.10 & 100.00 & 73.57 \\
\bottomrule
\end{tabular}}%
\ifdim\wd0>\linewidth\typeout{CVPRLAYOUT TOO WIDE tab5_supp_benchmarks}\setlength{\tabcolsep}{0pt}\else\setlength{\tabcolsep}{\dimexpr(\linewidth-\wd0)/24\relax}%
\sbox0{\begin{tabular}{@{}lllcccccccccc@{}}
\toprule
& & & \multicolumn{2}{c}{Questions} & & & \multicolumn{4}{c}{Long Side (px)} & \multicolumn{2}{c}{Megapixels} \\
\cmidrule(lr){4-5}\cmidrule(lr){8-11}\cmidrule(lr){12-13}
Benchmark & Venue & Answer & Total & Per Image & Images & Categories & Min & Median & Max & ${\geq}\,8{,}000$ (\%) & Median & Mean \\
\midrule
LRS-GRO~\cite{zoomearth} & CVPR 2026 & Open & 9{,}734 & 10.72 & 908 & 3 Levels, 20 Types & 1{,}500 & 4{,}399 & 27{,}328 & 32.05 & 16.00 & 47.51 \\
MME-RealWorld-RS~\cite{mmerealworld} & ICLR 2025 & Choice & 3{,}738 & 2.95 & 1{,}265 & 3 Types & 1{,}050 & 4{,}591 & 11{,}500 & 1.11 & 16.79 & 26.05 \\
LRS-VQA~\cite{lrsvqa} & ICCV 2025 & Open & 7{,}333 & 5.97 & 1{,}228 & 8 Types & 1{,}500 & 4{,}000 & 27{,}328 & 28.83 & 13.17 & 42.99 \\
XLRS-Bench~\cite{xlrsbench} & CVPR 2025 & Choice & 3{,}080 & 2.06 & 1{,}493 & 2 Dimensions & 1{,}408 & 10{,}000 & 11{,}500 & 65.10 & 100.00 & 73.57 \\
\bottomrule
\end{tabular}}%
\addtolength{\tabcolsep}{\dimexpr(\linewidth-\wd0)/24\relax}\fi%
\begin{adjustbox}{max width=\linewidth}
\begin{tabular}{@{}lllcccccccccc@{}}
\toprule
& & & \multicolumn{2}{c}{Questions} & & & \multicolumn{4}{c}{Long Side (px)} & \multicolumn{2}{c}{Megapixels} \\
\cmidrule(lr){4-5}\cmidrule(lr){8-11}\cmidrule(lr){12-13}
Benchmark & Venue & Answer & Total & Per Image & Images & Categories & Min & Median & Max & ${\geq}\,8{,}000$ (\%) & Median & Mean \\
\midrule
LRS-GRO~\cite{zoomearth} & CVPR 2026 & Open & 9{,}734 & 10.72 & 908 & 3 Levels, 20 Types & 1{,}500 & 4{,}399 & 27{,}328 & 32.05 & 16.00 & 47.51 \\
MME-RealWorld-RS~\cite{mmerealworld} & ICLR 2025 & Choice & 3{,}738 & 2.95 & 1{,}265 & 3 Types & 1{,}050 & 4{,}591 & 11{,}500 & 1.11 & 16.79 & 26.05 \\
LRS-VQA~\cite{lrsvqa} & ICCV 2025 & Open & 7{,}333 & 5.97 & 1{,}228 & 8 Types & 1{,}500 & 4{,}000 & 27{,}328 & 28.83 & 13.17 & 42.99 \\
XLRS-Bench~\cite{xlrsbench} & CVPR 2025 & Choice & 3{,}080 & 2.06 & 1{,}493 & 2 Dimensions & 1{,}408 & 10{,}000 & 11{,}500 & 65.10 & 100.00 & 73.57 \\
\bottomrule
\end{tabular}
\end{adjustbox}
\end{table*}

\subsection{Benchmark Datasets}
\label{sec:supp_bench_detail}
\textbf{LRS-GRO.}
LRS-GRO~\cite{zoomearth} asks open-ended questions at three spatial levels of large remote sensing scenes, with $9{,}734$ test questions on $908$ images whose long side runs from $1{,}500$ to $27{,}328$ pixels.
The $2{,}328$ global questions mostly concern the scene type, its urban or rural character, object number, and season, with fewer on function, attributes, and localization.
The $2{,}296$ region questions ask about function, other visual features, object category, existence, status, and counting, and the $5{,}110$ object questions ask about position, color, shape, state, category, material, and function of single objects.
Each region and object question has an evidence box on a $1{,}024$ grid of the long side, and a quarter of them cover fewer than $10$ overview tokens.

\textbf{MME-RealWorld-RS.}
MME-RealWorld-RS is the remote sensing part of MME-RealWorld~\cite{mmerealworld}, a benchmark of high-resolution real-world images.
It holds $3{,}738$ five-option questions on $1{,}265$ images with a long side from $1{,}050$ to $11{,}500$ pixels and a median of $4{,}591$.
The questions ask for the color of an object ($1{,}255$), the number of objects in a part of the image ($1{,}226$), or the position of an object in the scene ($1{,}257$).
Every question offers an option stating that the image does not show its target, which discourages answering without finding it.

\textbf{LRS-VQA.}
LRS-VQA~\cite{lrsvqa} asks open-ended questions on large remote sensing images.
Its $7{,}333$ questions on $1{,}228$ images, with a long side from $1{,}500$ to $27{,}328$ pixels and a median of $4{,}000$, fall into eight categories, rural or urban ($1{,}252$), counting ($1{,}199$), object status ($1{,}000$), reasoning ($1{,}000$), object category ($987$), object shape ($885$), object color ($765$), and object background ($245$).
Its questions form three subsets, FAIR, Bridge, and STAR, with $2{,}272$, $1{,}062$, and $3{,}999$ questions on $323$, $419$, and $486$ images, and its answers are short phrases scored by word-sense similarity above a threshold of $0.8$.
The $908$ images of LRS-GRO also appear in LRS-VQA, which asks its own questions about the same scenes and their objects.

\textbf{XLRS-Bench.}
XLRS-Bench~\cite{xlrsbench} evaluates the perception and reasoning of MLLMs on UHR remote sensing images.
Its lite version holds $3{,}080$ multiple-choice questions with four or two options on $1{,}493$ images (\cref{tab:supp_benchmarks}).
Its images are large even for UHR benchmarks, with a median long side of $10{,}000$ pixels, more than twice that of the other three, a median of $100$ megapixels, and $65\%$ of them at least $8{,}000$ pixels on the long side.
Its questions fall into two dimensions, perception with $2{,}620$ questions and reasoning with $460$, as in the Perc.\ and Reas.\ columns of \cref{tab:main}, and $60$ reasoning questions pair two images of the same area taken at different times.
Many perception targets are tiny, as the object-property questions cover a median of $0.009\%$ of the image or $0.31$ tokens of a $2{,}048$-pixel overview, and $64\%$ of them fall below one token.

\subsection{Remote Sensing as an Extreme Case}
\label{sec:supp_domain}
\begin{table}[t]
\centering
\caption{Image and evidence size of natural and remote sensing benchmarks at a $2{,}048$-pixel overview of $32$-pixel tokens, with evidence medians over V* and XLRS-Bench.}
\label{tab:supp_domain}
\fontsize{7.5}{8.8}\selectfont
\setlength{\tabcolsep}{4pt}
\renewcommand{\arraystretch}{1.0}
\sbox0{\setlength{\tabcolsep}{0pt}\begin{tabular}{@{}lcccc@{}}
\toprule
& Max Long & Long Side & Max & Overview \\
Benchmark & Side (px) & ${\geq}\,8{,}000$ (\%) & Megapixels & Shrink (${\times}$) \\
\midrule
V*~\cite{vstar} & 5{,}759 & 0.00 & 8.29 & 2.81 \\
HR-Bench 8K~\cite{dc2} & 7{,}680 & 0.00 & 58.98 & 3.75 \\
\midrule
LRS-GRO~\cite{zoomearth} & 27{,}328 & 32.05 & 650.00 & 13.34 \\
MME-RealWorld-RS~\cite{mmerealworld} & 11{,}500 & 1.11 & 86.25 & 5.62 \\
LRS-VQA~\cite{lrsvqa} & 27{,}328 & 28.83 & 650.00 & 13.34 \\
XLRS-Bench~\cite{xlrsbench} & 11{,}500 & 65.10 & 100.00 & 5.62 \\
\midrule
& Evidence & Evidence & Below One & Central \\
Benchmark & Share (\%) & Tokens & Token (\%) & Quarter (\%) \\
\midrule
V*~\cite{vstar} & 0.077 & 2.00 & 27.75 & 43.98 \\
\midrule
XLRS-Bench~\cite{xlrsbench} & 0.009 & 0.31 & 64.22 & 36.63 \\
\bottomrule
\end{tabular}}%
\ifdim\wd0>\linewidth\typeout{CVPRLAYOUT TOO WIDE tab6_supp_domain}\setlength{\tabcolsep}{0pt}\else\setlength{\tabcolsep}{\dimexpr(\linewidth-\wd0)/8\relax}%
\sbox0{\begin{tabular}{@{}lcccc@{}}
\toprule
& Max Long & Long Side & Max & Overview \\
Benchmark & Side (px) & ${\geq}\,8{,}000$ (\%) & Megapixels & Shrink (${\times}$) \\
\midrule
V*~\cite{vstar} & 5{,}759 & 0.00 & 8.29 & 2.81 \\
HR-Bench 8K~\cite{dc2} & 7{,}680 & 0.00 & 58.98 & 3.75 \\
\midrule
LRS-GRO~\cite{zoomearth} & 27{,}328 & 32.05 & 650.00 & 13.34 \\
MME-RealWorld-RS~\cite{mmerealworld} & 11{,}500 & 1.11 & 86.25 & 5.62 \\
LRS-VQA~\cite{lrsvqa} & 27{,}328 & 28.83 & 650.00 & 13.34 \\
XLRS-Bench~\cite{xlrsbench} & 11{,}500 & 65.10 & 100.00 & 5.62 \\
\midrule
& Evidence & Evidence & Below One & Central \\
Benchmark & Share (\%) & Tokens & Token (\%) & Quarter (\%) \\
\midrule
V*~\cite{vstar} & 0.077 & 2.00 & 27.75 & 43.98 \\
\midrule
XLRS-Bench~\cite{xlrsbench} & 0.009 & 0.31 & 64.22 & 36.63 \\
\bottomrule
\end{tabular}}%
\addtolength{\tabcolsep}{\dimexpr(\linewidth-\wd0)/8\relax}\fi%
\begin{adjustbox}{max width=\linewidth}
\begin{tabular}{@{}lcccc@{}}
\toprule
& Max Long & Long Side & Max & Overview \\
Benchmark & Side (px) & ${\geq}\,8{,}000$ (\%) & Megapixels & Shrink (${\times}$) \\
\midrule
V*~\cite{vstar} & 5{,}759 & 0.00 & 8.29 & 2.81 \\
HR-Bench 8K~\cite{dc2} & 7{,}680 & 0.00 & 58.98 & 3.75 \\
\midrule
LRS-GRO~\cite{zoomearth} & 27{,}328 & 32.05 & 650.00 & 13.34 \\
MME-RealWorld-RS~\cite{mmerealworld} & 11{,}500 & 1.11 & 86.25 & 5.62 \\
LRS-VQA~\cite{lrsvqa} & 27{,}328 & 28.83 & 650.00 & 13.34 \\
XLRS-Bench~\cite{xlrsbench} & 11{,}500 & 65.10 & 100.00 & 5.62 \\
\midrule
& Evidence & Evidence & Below One & Central \\
Benchmark & Share (\%) & Tokens & Token (\%) & Quarter (\%) \\
\midrule
V*~\cite{vstar} & 0.077 & 2.00 & 27.75 & 43.98 \\
\midrule
XLRS-Bench~\cite{xlrsbench} & 0.009 & 0.31 & 64.22 & 36.63 \\
\bottomrule
\end{tabular}
\end{adjustbox}
\end{table}

\begin{figure}[t]
\centering
\includegraphics[width=\linewidth]{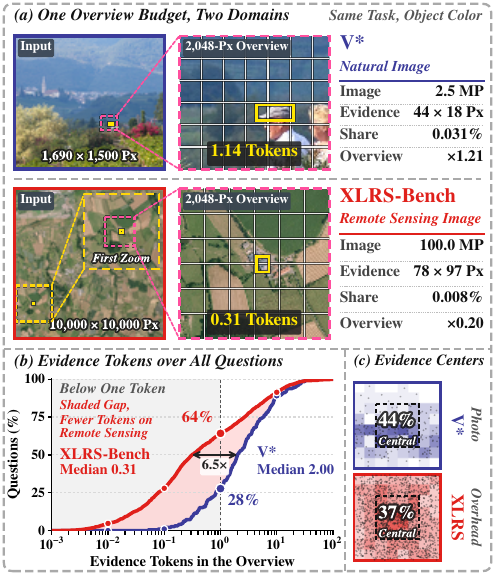}
\caption{Evidence under one $2{,}048$-pixel overview budget, in (a) a natural and a remote sensing example chosen by a fixed rule, and over all questions in (b) evidence tokens and (c) evidence centers.}
\label{fig:supp_domain}
\end{figure}
UHR remote sensing images, up to $27{,}328$ pixels per side, appear to pose the conflict between detail and context in a stronger form than natural images (\cref{tab:supp_domain}), as a $2{,}048$-pixel overview shrinks them up to about $13$ times per side, against less than $4$ times on HR-Bench 8K~\cite{dc2}.
On XLRS-Bench the object-property evidence covers a median of $0.009\%$ of the image, and $64\%$ of it falls below one overview token, against $28\%$ on V*~\cite{vstar}.
A target of $78\times97$ pixels thus receives $0.31$ tokens, against $1.14$ for a $44\times18$-pixel target in a natural image (\cref{fig:supp_domain}).
Captured from overhead, the evidence also lies less often in the central quarter of the image, $25\%$ on LRS-GRO and $37\%$ on XLRS-Bench against $44\%$ on V*.
These properties may leave the overview few tokens on the evidence and a weak prior on its location, which motivates attention-guided token reallocation within the scene, as \method does.

\subsection{Evaluation Protocol Details}
\label{sec:supp_protocol}
\textbf{Answer Scoring Rules.}
Each benchmark keeps its official scoring rule.
On the open-ended LRS-GRO, a lower-cased prediction is correct if it equals the ground truth or if, after lemmatization, a pair of their word senses reaches a path similarity of $0.8$~\cite{zoomearth}, and LRS-VQA applies its official rule with the same threshold~\cite{lrsvqa}.
On the multiple-choice MME-RealWorld-RS and XLRS-Bench, the choice matcher compares the predicted options with the ground-truth set and accepts the answer only when the two sets are equal, so a multi-select question needs all its options.
Trailing periods are removed, and tagged answers are parsed by each method's official extractor.

\textbf{Accuracy and Averaging Metrics.}
Every accuracy, given in percent with two decimals, is the share of correct answers among the questions it covers.
The Avg.\ of a benchmark in \cref{tab:main} divides the correct answers by all of its questions, the question-weighted mean of its level, category, or subset columns.
The Mean of the ablation and generality tables is the equal-weight average of the Avg.\ of the four benchmarks.
The AA of LRS-VQA in \cref{tab:main_lrsvqa} weights its eight categories equally, complementing the question-weighted Avg., and means, AA, and gains are computed from the displayed values and then rounded.

\begin{figure*}[t]
\centering
\includegraphics[width=\textwidth]{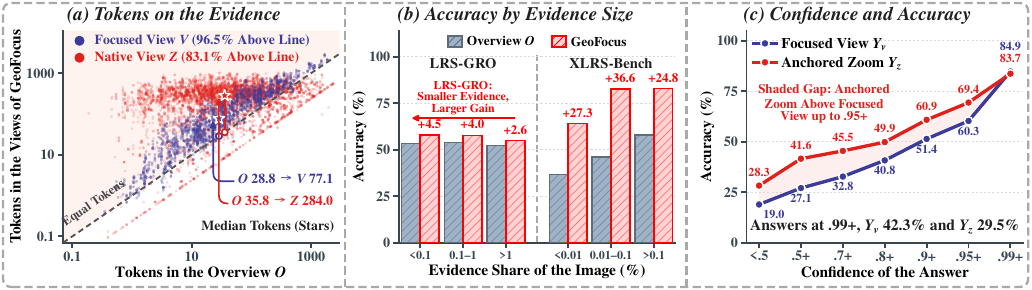}
\caption{Analysis of \method. (a) Visual tokens on the evidence of LRS-GRO questions in the overview $O$, the focused view $V$, and the native view $Z$, the latter where the region holds the evidence, with points above the dashed line gaining tokens. (b) Accuracy of $O$ and \method by the share of the image the evidence covers. (c) Accuracy of both answers of \method by their confidence on LRS-GRO.}
\label{fig:supp_analysis}
\end{figure*}
\section{Additional Implementation Details}
\label{sec:supp_impl}\label{sec:supp_prompts}

\subsection{\method Settings}
\method runs with one configuration on all benchmarks, the settings of \cref{sec:setup}.
Regions are padded by a quarter on each side, and the focused view is rendered from the image resampled to at most $8{,}192$ pixels per side. The generated box is read in the relative frame of $0$ to $1{,}000$ used by Qwen3-VL, and as pixels of the full image when a coordinate exceeds $1{,}000$.
\method answers from $V$ and $[\bar V,Z]$ after a few short generations that prepare these views, and reads the generic prompt once per image.
The pointing accuracy of \cref{tab:supp_pointing} uses held-out region- and object-level questions of the LRS-GRO training split, each with its annotated evidence box, against which each attention peak or box center is checked.

\subsection{Compared Methods}
Methods with public weights run their official inference code, and training-free methods run on the same Qwen3-VL-8B with their official algorithms and prompts.
All methods share the same scorers of \cref{sec:supp_protocol}, and general MLLMs answer each question directly.

\subsection{Prompt Templates}
Here \texttt{\{question\}} is the question, and multiple-choice questions keep the prompt format of their benchmark together with their listed options.
\begin{itemize}[leftmargin=*,itemsep=1pt,topsep=2pt]
\item Answer prompt for every view, ``\texttt{\{question\}} Answer the question using a single word or phrase.''
\item Generic prompt for the attention default (\cref{sec:sra}), ``Write a general description of the image.''
\item Grounding prompt, ``Question: \texttt{\{question\}} Locate the single image region that contains the visual evidence needed to answer this question. Output its bounding box in JSON format: \{"bbox\_2d": [x1, y1, x2, y2]\}.''
\item The grounding prompt locates the region with the original question, and the anchored zoom then asks $q_w$, written by the MLLM with a Where-and-What prompt~\cite{radar}, which keeps the intent and type of the question and removes the position words that refer to the whole image. Options are kept, and an unparsable output falls back to the original question. The first relative-position question of LRS-GRO and the first spatial-relationship question of XLRS-Bench become ``What is located directly to the left of the semicircular landscaped area?'' and ``What is the position of the triangular parking lot relative to the white rectangular building in the center?'', from ``\ldots\ left of the right-side semicircular landscaped area?'' and ``\ldots\ triangular parking lot within the town, relative to the white rectangular building in the center of the picture?''. The first counting question of XLRS-Bench, ``How many ships are there in the entire picture?'', becomes ``How many ships are there?'', which the anchored-zoom prompt given below directs to the whole focused view.
\item Plain crop $[O,Z]$, ``Image~1 is the full scene. Image~2 is a zoomed-in view of one region of it.''
\item Native view anchored on the overview $[\bar O,Z]$, ``Image~1 is the full scene; the red box marks one region. Image~2 is a zoomed-in view of the region inside the red box.''
\item \looseness=-1 $V$ alone, ``The image is warped: the regions most relevant to the question are magnified and the rest is compressed, but every object keeps its relative position in the scene.''
\item \looseness=-1 Anchored zoom, ``Image~1 is the full scene, warped so that the regions most relevant to the question are magnified while every object keeps its relative position; the red box marks one region. Image~2 is a zoomed-in view of the region inside the red box. Use Image~1 for the overall scene, for where things are located, and for counts over the whole image; use Image~2 for fine details of that region.''
\end{itemize}

\section{Analysis of \method}
\label{sec:supp_analysis}

\subsection{Where the Model Looks}
\label{sec:supp_problems}
On the $\lnSraSinkN$ LRS-GRO questions of a sample of the test images, $A^{\ell}$ puts $\lnSraSinkALo$ to $\lnSraSinkAHi\%$ of its mass in layers $14$--$27$ on the $1\%$ of visual tokens with the highest $G^{\ell}$ (\cref{fig:observations}(a)), and $\tilde A^{\ell}$ at most $\lnSraSinkRelHi\%$.
\Cref{tab:supp_pointing} gives the pointing accuracy of this attention, the share of held-out LRS-GRO questions whose attention peak lies in the evidence.
Raw attention peaks inside the evidence for $1.6$ to $2.2\%$ of them, as it peaks on the sinks, and dividing it by the default of the generic prompt raises this to $39.35$, $55.51$, and $34.35\%$ in layers $14$--$27$ for the three signals, highest for the question tokens that SRA reads in Stage~1.
The center of the box generated by the model lies inside the evidence for $68.33\%$ of the questions, a useful anchor for the native view of Stage~3.
On the $745$ MME-RealWorld-RS questions of a sample of the test images, the focused view alone reaches $62.42\%$ when warped by the map and $46.58\%$ by the box.
In the full method, the arbitrated rows of \cref{tab:ablation} contrast the overview and the focused view, since a uniform map turns $V$ into $O$ and $[\bar V,Z]$ into $[\bar O,Z]$, and the map adds $1.55$ points to the mean, most on MME-RealWorld-RS ($+5.51$).

\begin{table}[t]
\centering
\caption{Pointing accuracy (\%) on held-out LRS-GRO questions. Shaded rows are the two steps of \method.}
\label{tab:supp_pointing}
\setlength{\tabcolsep}{3pt}
\scriptsize
\sbox0{\setlength{\tabcolsep}{0pt}\begin{tabular}{@{}llcccc@{}}
\toprule
& & \multicolumn{4}{c}{Text Layers Averaged} \\
\cmidrule(lr){3-6}
Signal & Map & 14--27 & 24--35 & 0--35 & 35 \\
\midrule
Answer Start & Raw & 1.59 & 1.59 & 1.59 & 2.19 \\
 & Relative & 39.35 & 31.37 & 35.68 & 7.42 \\
\midrule
Question Tokens & Raw & 1.59 & 1.59 & 1.59 & 2.04 \\
\rowcolor{oursrow} {} & \textbf{Relative (SRA, Stage 1)} & 55.51 & 47.18 & 54.94 & 7.91 \\
\midrule
Answer Tokens & Raw & 1.63 & 1.59 & 1.59 & 2.08 \\
 & Relative & 34.35 & 19.03 & 31.37 & 5.90 \\
\midrule
\multicolumn{1}{@{}>{\columncolor{oursrow}[0pt][\tabcolsep]}l}{Generated Box} & \multicolumn{1}{>{\columncolor{oursrow}}l}{\textbf{Center (Anchor, Stage 3)}} & \multicolumn{4}{>{\columncolor{oursrow}[\tabcolsep][0pt]}c@{}}{68.33} \\
\bottomrule
\end{tabular}}%
\ifdim\wd0>\linewidth\typeout{CVPRLAYOUT TOO WIDE tab7_supp_pointing}\setlength{\tabcolsep}{0pt}\else\setlength{\tabcolsep}{\dimexpr(\linewidth-\wd0)/10\relax}%
\sbox0{\begin{tabular}{@{}llcccc@{}}
\toprule
& & \multicolumn{4}{c}{Text Layers Averaged} \\
\cmidrule(lr){3-6}
Signal & Map & 14--27 & 24--35 & 0--35 & 35 \\
\midrule
Answer Start & Raw & 1.59 & 1.59 & 1.59 & 2.19 \\
 & Relative & 39.35 & 31.37 & 35.68 & 7.42 \\
\midrule
Question Tokens & Raw & 1.59 & 1.59 & 1.59 & 2.04 \\
\multicolumn{1}{@{}>{\columncolor{oursrow}[0pt][\tabcolsep]}l}{{}} & \multicolumn{1}{>{\columncolor{oursrow}}l}{\textbf{Relative (SRA, Stage 1)}} & \multicolumn{1}{>{\columncolor{oursrow}}c}{55.51} & \multicolumn{1}{>{\columncolor{oursrow}}c}{47.18} & \multicolumn{1}{>{\columncolor{oursrow}}c}{54.94} & \multicolumn{1}{>{\columncolor{oursrow}[\tabcolsep][0pt]}c@{}}{7.91} \\
\midrule
Answer Tokens & Raw & 1.63 & 1.59 & 1.59 & 2.08 \\
 & Relative & 34.35 & 19.03 & 31.37 & 5.90 \\
\midrule
\multicolumn{1}{@{}>{\columncolor{oursrow}[0pt][\tabcolsep]}l}{Generated Box} & \multicolumn{1}{>{\columncolor{oursrow}}l}{\textbf{Center (Anchor, Stage 3)}} & \multicolumn{4}{>{\columncolor{oursrow}[\tabcolsep][0pt]}c@{}}{68.33} \\
\bottomrule
\end{tabular}}%
\addtolength{\tabcolsep}{\dimexpr(\linewidth-\wd0)/10\relax}\fi%
\begin{adjustbox}{max width=\linewidth}
\begin{tabular}{@{}llcccc@{}}
\toprule
& & \multicolumn{4}{c}{Text Layers Averaged} \\
\cmidrule(lr){3-6}
Signal & Map & 14--27 & 24--35 & 0--35 & 35 \\
\midrule
Answer Start & Raw & 1.59 & 1.59 & 1.59 & 2.19 \\
 & Relative & 39.35 & 31.37 & 35.68 & 7.42 \\
\midrule
Question Tokens & Raw & 1.59 & 1.59 & 1.59 & 2.04 \\
\multicolumn{1}{@{}>{\columncolor{oursrow}[0pt][\tabcolsep]}l}{{}} & \multicolumn{1}{>{\columncolor{oursrow}}l}{\textbf{Relative (SRA, Stage 1)}} & \multicolumn{1}{>{\columncolor{oursrow}}c}{55.51} & \multicolumn{1}{>{\columncolor{oursrow}}c}{47.18} & \multicolumn{1}{>{\columncolor{oursrow}}c}{54.94} & \multicolumn{1}{>{\columncolor{oursrow}[\tabcolsep][0pt]}c@{}}{7.91} \\
\midrule
Answer Tokens & Raw & 1.63 & 1.59 & 1.59 & 2.08 \\
 & Relative & 34.35 & 19.03 & 31.37 & 5.90 \\
\midrule
\multicolumn{1}{@{}>{\columncolor{oursrow}[0pt][\tabcolsep]}l}{Generated Box} & \multicolumn{1}{>{\columncolor{oursrow}}l}{\textbf{Center (Anchor, Stage 3)}} & \multicolumn{4}{>{\columncolor{oursrow}[\tabcolsep][0pt]}c@{}}{68.33} \\
\bottomrule
\end{tabular}
\end{adjustbox}
\tablenote{\linewidth}{Pointing accuracy is the share of the $2{,}643$ held-out questions whose attention peak or box center lies in the evidence. The signals read the attention at the answer start, over the question tokens, or over the answer tokens. Relative divides Raw by the attention of a generic prompt, and columns average the given layers of the $36$ ($0$--$35$). On the $7{,}406$ test questions, the shaded rows reach $55.33$ with layers $14$--$27$ and $68.90$.}
\end{table}

\subsection{Tokens on the Evidence}
\label{sec:supp_tokens}
\Cref{fig:supp_analysis}(a) counts the visual tokens that cover the annotated evidence of region- and object-level LRS-GRO questions.
On the $1{,}500$ of these questions among the $\lnSraSinkN$ of \cref{sec:supp_problems}, the focused view gives the evidence more tokens than the overview for $\lnAlwEnl\%$ of them and raises the median from $28.8$ to $77.1$ tokens, within the same budget of $4{,}096$ tokens.
The generated region holds the center of the evidence for $78.1\%$ of the $7{,}406$ such test questions, and on the $5{,}778$ of these whose evidence box has nonzero area the native view raises the median from $35.8$ to $284.0$ tokens, more than the overview gives for $83.1\%$ of them.
The two views thus resolve the evidence at two scales, the focused view inside the whole scene and the anchored zoom from the full-resolution image, which gives the median evidence about eight times the tokens it receives in the overview.

\subsection{Anchored Zoom and Confidence Arbitration}
\label{sec:supp_variants}
Arbitration gives a mean accuracy of $\lnMeanfinal$, against $\lnMeanlensonly$ and $\lnMeanlzonly$ for either view alone (\cref{tab:ablation}).
Both answers come from one model in one answer format, so the arbitration compares their confidence directly with $\delta=0$. The confidence that the arbitration compares, here the exponential of its mean log-probability, carries information, as the accuracy of both answers rises with it (\cref{fig:supp_analysis}(c)), from $\lnArbLensLo$ and $\lnArbLzLo\%$ below $0.5$ to $\lnArbLensHi$ and $\lnArbLzHi\%$ at $0.99$ or more on LRS-GRO.
Arbitration keeps the focused view for $\lnRouteLensGRO\%$ of LRS-GRO and $\lnRouteLensMME\%$ of MME-RealWorld-RS questions.
As the accuracy of both views rises with confidence, calibrating each view on held-out questions could make the two comparable and recover cases such as those of \cref{fig:failures}.

\begin{table*}[t]
\centering
\caption{Results on LRS-GRO at its global, region, and object levels by question category~\cite{zoomearth} (accuracy, \%).}
\label{tab:supp_lrsgro_all}
\fontsize{6.3}{7.6}\selectfont
\setlength{\tabcolsep}{4pt}
\renewcommand{\arraystretch}{1.0}
\sbox0{\setlength{\tabcolsep}{0pt}\begin{tabular}{@{}lccccccccccccccccccccc@{}}
\toprule
& \multicolumn{7}{c}{Global} & \multicolumn{6}{c}{Region} & \multicolumn{7}{c}{Object} & \\
\cmidrule(lr){2-8}\cmidrule(lr){9-14}\cmidrule(lr){15-21}
Method & Attr. & Count & Func. & Loc. & Scene & Season & U/R & Count & Cat. & Exist. & Feat. & Func. & Status & Cat. & Color & Func. & Mat. & Pos. & Shape & State & Avg. \\
\midrule
\multicolumn{22}{@{}l}{\textbf{\textit{General MLLMs, Direct Answer}}} \\
IXC-2.5~\cite{ixc25} & \rkthree{78.85} & 30.33 & \rkfour{27.42} & \rkone{80.00} & 85.78 & 56.72 & \rkthree{92.26} & 20.08 & 35.33 & 70.70 & 56.77 & 10.49 & 62.08 & 58.49 & 47.25 & 46.52 & 74.52 & 10.10 & 55.31 & 70.29 & 53.74 \\
Qwen2-VL~\cite{qwen2vl} & 75.00 & 34.15 & \rkthree{29.03} & 71.11 & 90.44 & 53.78 & 88.91 & 26.51 & \rkfour{40.18} & 75.21 & 51.61 & 16.27 & 62.39 & 66.62 & 47.58 & \rkfour{52.17} & 69.50 & 8.79 & 54.58 & 70.04 & 54.94 \\
Qwen2.5-VL-7B~\cite{qwen25vl} & \rkfour{76.92} & 40.16 & \rkfour{27.42} & \rktwo{77.78} & 89.87 & 56.72 & \rktwo{93.14} & 25.70 & \rkone{43.42} & 65.63 & 56.99 & 11.99 & 64.83 & \rkthree{69.33} & 48.46 & 50.00 & 71.24 & 10.86 & 54.33 & 67.86 & 55.69 \\
Qwen2.5-VL-32B~\cite{qwen25vl} & \rktwo{80.77} & 45.90 & \rkfour{27.42} & \rkfour{73.33} & 90.33 & 57.56 & 90.66 & 28.11 & 34.41 & \rktwo{78.03} & 58.49 & 16.70 & 68.50 & \rkone{70.04} & 48.46 & \rkthree{52.61} & 77.80 & 14.77 & 57.26 & 68.76 & 57.54 \\
InternVL3~\cite{internvl3} & \rkone{82.69} & 44.81 & \rkone{32.26} & \rkthree{75.56} & 88.96 & 51.26 & 87.15 & 27.31 & 33.26 & 70.42 & 59.35 & 15.42 & 67.89 & 57.49 & 49.67 & 51.30 & 70.46 & 9.45 & 53.72 & 72.09 & 54.86 \\
LLaVA-OV-1.5~\cite{llavaov15} & 73.08 & 36.61 & \rkfour{27.42} & 71.11 & 88.17 & 51.26 & 90.07 & 28.51 & \rkthree{41.57} & \rktwo{78.03} & 57.42 & 18.42 & 59.63 & 59.91 & 48.90 & 47.61 & 76.25 & 10.75 & 52.75 & 70.93 & 55.22 \\
\midrule
\multicolumn{22}{@{}l}{\textbf{\textit{Remote Sensing MLLMs}}} \\
SkySenseGPT~\cite{skysensegpt} & \rkfour{76.92} & 28.96 & \rkfour{27.42} & 71.11 & 80.09 & 39.50 & 81.75 & 18.47 & 24.71 & 67.04 & 48.17 & 10.28 & 67.58 & 50.07 & 29.34 & 41.74 & 62.55 & 5.21 & 45.91 & 62.87 & 46.09 \\
EarthDial~\cite{earthdial} & 51.92 & 28.96 & 19.35 & 60.00 & 80.55 & 38.24 & 77.23 & 14.46 & 17.78 & 60.85 & 39.35 & 2.14 & 45.87 & 54.35 & 36.81 & 37.39 & 50.58 & 6.84 & 42.74 & 58.00 & 43.02 \\
GeoZero~\cite{geozero} & 50.00 & 35.52 & \rkfour{27.42} & 68.89 & 84.64 & 25.63 & 74.16 & 29.32 & 23.56 & 62.25 & 62.15 & 16.06 & 55.66 & 67.48 & 52.64 & 44.57 & 74.13 & 7.60 & 62.15 & 60.18 & 51.88 \\
RemoteReasoner~\cite{remotereasoner} & 71.15 & 32.79 & 25.81 & 71.11 & 85.67 & 15.13 & 56.35 & 18.88 & 24.48 & 56.62 & 36.77 & 0.64 & 49.24 & 25.11 & 28.68 & 12.61 & 41.89 & 4.34 & 44.44 & 41.49 & 36.06 \\
Geo-R1~\cite{geor1} & 30.77 & 22.40 & 14.52 & 60.00 & 81.11 & 38.66 & 54.16 & 16.87 & 13.39 & 9.86 & 47.74 & 1.28 & 30.89 & 35.24 & 41.10 & 21.52 & 58.69 & 2.71 & 50.31 & 29.83 & 35.63 \\
RS-EoT~\cite{rseot} & \rkone{82.69} & 37.70 & \rkfour{27.42} & \rkfour{73.33} & 83.85 & 41.60 & 67.45 & 22.89 & 26.79 & 67.32 & 53.12 & 4.28 & 65.44 & 59.20 & 47.03 & 41.96 & 68.92 & 7.49 & 59.46 & 66.20 & 50.22 \\
\midrule
\multicolumn{22}{@{}l}{\textbf{\textit{UHR Methods, Trained}}} \\
Coarse-to-Fine~\cite{lrsvqa} & \rktwo{80.77} & 33.88 & 22.58 & \rkfour{73.33} & 85.55 & 35.71 & 88.76 & 19.68 & 19.63 & 68.73 & 48.17 & 5.35 & 55.35 & 24.11 & 35.27 & 30.22 & 60.23 & 9.77 & 42.12 & 63.25 & 44.54 \\
Chain-of-Focus~\cite{chainoffocus} & 71.15 & 35.25 & \rkthree{29.03} & \rktwo{77.78} & 88.62 & 43.70 & 76.79 & 24.10 & 38.11 & 66.20 & 63.66 & 7.07 & 66.36 & 63.91 & 48.79 & 42.17 & 76.06 & 10.42 & 57.51 & 68.25 & 53.56 \\
VLM-R3~\cite{vlmr3} & \rkthree{78.85} & 40.98 & \rkfour{27.42} & \rktwo{77.78} & \rktwo{91.58} & 49.16 & \rkthree{92.26} & 21.69 & 34.18 & 66.20 & 54.62 & 7.49 & 65.75 & \rkfour{69.19} & 46.26 & \rktwo{54.78} & 76.64 & 6.95 & 56.90 & 68.12 & 55.01 \\
ZoomEarth~\cite{zoomearth} & 57.69 & 17.49 & \rktwo{30.65} & 57.78 & 83.39 & 33.19 & 86.57 & 22.09 & 28.64 & 64.23 & 60.22 & \rkone{24.41} & 57.80 & 68.62 & 48.57 & \rkfour{52.17} & 69.50 & 7.49 & 61.17 & 67.73 & 52.98 \\
GeoEyes~\cite{geoeyes} & 65.38 & 28.14 & 25.81 & 46.67 & 86.80 & 39.08 & 79.56 & 17.67 & 18.94 & 63.66 & 41.08 & 7.49 & 44.65 & 47.50 & 38.79 & 22.83 & 57.53 & 5.65 & 43.35 & 49.81 & 42.98 \\
Q-Zoom~\cite{qzoom} & \rktwo{80.77} & 40.98 & \rkfour{27.42} & \rktwo{77.78} & 90.44 & 54.62 & \rkone{94.60} & 27.71 & 38.34 & 75.49 & 60.22 & 11.56 & 66.67 & 66.33 & 50.33 & 48.91 & 73.17 & 13.36 & 59.95 & 72.22 & 57.29 \\
\midrule
\multicolumn{22}{@{}l}{\textbf{\textit{UHR Methods, Training-Free}}} \\
ZoomEye~\cite{zoomeye} & \rkfour{76.92} & 45.90 & \rkfour{27.42} & \rkfour{73.33} & \rkthree{91.24} & \rkone{63.03} & 88.61 & \rkfour{36.55} & \rkthree{41.57} & \rktwo{78.03} & 65.81 & 17.56 & \rktwo{71.56} & 67.48 & \rkthree{56.70} & 46.30 & \rkthree{78.57} & \rkfour{16.40} & \rkthree{65.69} & \rkthree{75.42} & \rkthree{60.35} \\
ViCrop~\cite{vicrop} & \rkthree{78.85} & \rkfour{48.36} & \rkfour{27.42} & \rktwo{77.78} & 89.87 & 57.14 & 87.74 & \rkone{39.36} & 36.72 & \rktwo{78.03} & \rkone{71.83} & \rkfour{21.41} & \rkfour{69.72} & 62.48 & \rkfour{55.49} & 45.65 & 73.55 & \rktwo{17.26} & 62.03 & 72.60 & 59.18 \\
Zoom-Refine~\cite{zoomrefine} & \rkfour{76.92} & 44.81 & \rkfour{27.42} & \rkone{80.00} & \rkfour{90.78} & 51.26 & 88.76 & 32.13 & \rktwo{42.49} & 72.68 & \rktwo{71.18} & \rkthree{21.84} & 67.28 & 67.90 & 54.07 & 49.78 & 76.45 & 15.85 & \rkfour{63.74} & \rkfour{74.26} & 59.60 \\
ZoomSearch~\cite{zoomsearch} & 69.23 & 34.15 & 25.81 & 64.44 & 78.38 & 50.00 & 82.48 & 23.69 & 35.33 & 72.96 & 63.87 & 17.56 & \rkthree{70.64} & 61.34 & 51.54 & 44.13 & \rkfour{78.19} & 14.01 & 61.66 & 72.86 & 55.17 \\
HiDe~\cite{hide} & \rkthree{78.85} & \rktwo{49.45} & \rkfour{27.42} & \rktwo{77.78} & 90.67 & \rkfour{59.24} & 89.05 & \rktwo{38.96} & 36.95 & \rkone{78.31} & 69.68 & 17.99 & 69.42 & 67.48 & \rkone{58.35} & 46.74 & 77.03 & \rkthree{16.61} & \rktwo{66.54} & \rktwo{76.44} & \rktwo{60.66} \\
AttWarp~\cite{attwarp} & \rktwo{80.77} & \rkone{50.82} & \rkfour{27.42} & \rktwo{77.78} & \rkthree{91.24} & \rktwo{62.18} & 88.18 & 33.33 & 36.26 & \rkthree{77.18} & \rkthree{70.54} & \rktwo{23.77} & 67.89 & 67.62 & 54.40 & 47.83 & \rkthree{78.57} & 15.31 & 63.25 & 73.11 & \rkfour{59.94} \\
WeaveEarth~\cite{weaveearth} & \rkthree{78.85} & \rkthree{48.63} & \rktwo{30.65} & 71.11 & 89.76 & 47.48 & 82.77 & 30.52 & 27.94 & \rkfour{76.90} & 66.67 & 6.21 & 62.08 & \rkone{70.04} & 55.16 & \rkone{55.65} & \rkone{79.92} & 6.95 & \rkone{67.77} & 69.65 & 57.29 \\
\midrule
\rowcolor{oursrow} \textbf{\method} (Ours) & \rkfour{76.92} & 46.72 & \rkfour{27.42} & 71.11 & \rkone{92.04} & \rkthree{59.66} & \rkfour{90.80} & \rkthree{38.15} & 37.88 & \rktwo{78.03} & \rkfour{70.11} & 19.70 & \rkone{75.54} & \rktwo{69.90} & \rktwo{58.13} & 48.48 & \rktwo{79.73} & \rkone{19.22} & \rktwo{66.54} & \rkone{76.95} & \rkone{61.76} \\
\bottomrule
\end{tabular}}%
\ifdim\wd0>\linewidth\typeout{CVPRLAYOUT TOO WIDE tab8_supp_lrsgro}\setlength{\tabcolsep}{0pt}\else\setlength{\tabcolsep}{\dimexpr(\linewidth-\wd0)/42\relax}%
\sbox0{\begin{tabular}{@{}lccccccccccccccccccccc@{}}
\toprule
& \multicolumn{7}{c}{Global} & \multicolumn{6}{c}{Region} & \multicolumn{7}{c}{Object} & \\
\cmidrule(lr){2-8}\cmidrule(lr){9-14}\cmidrule(lr){15-21}
Method & Attr. & Count & Func. & Loc. & Scene & Season & U/R & Count & Cat. & Exist. & Feat. & Func. & Status & Cat. & Color & Func. & Mat. & Pos. & Shape & State & Avg. \\
\midrule
\multicolumn{22}{@{}l}{\textbf{\textit{General MLLMs, Direct Answer}}} \\
IXC-2.5~\cite{ixc25} & \rkthree{78.85} & 30.33 & \rkfour{27.42} & \rkone{80.00} & 85.78 & 56.72 & \rkthree{92.26} & 20.08 & 35.33 & 70.70 & 56.77 & 10.49 & 62.08 & 58.49 & 47.25 & 46.52 & 74.52 & 10.10 & 55.31 & 70.29 & 53.74 \\
Qwen2-VL~\cite{qwen2vl} & 75.00 & 34.15 & \rkthree{29.03} & 71.11 & 90.44 & 53.78 & 88.91 & 26.51 & \rkfour{40.18} & 75.21 & 51.61 & 16.27 & 62.39 & 66.62 & 47.58 & \rkfour{52.17} & 69.50 & 8.79 & 54.58 & 70.04 & 54.94 \\
Qwen2.5-VL-7B~\cite{qwen25vl} & \rkfour{76.92} & 40.16 & \rkfour{27.42} & \rktwo{77.78} & 89.87 & 56.72 & \rktwo{93.14} & 25.70 & \rkone{43.42} & 65.63 & 56.99 & 11.99 & 64.83 & \rkthree{69.33} & 48.46 & 50.00 & 71.24 & 10.86 & 54.33 & 67.86 & 55.69 \\
Qwen2.5-VL-32B~\cite{qwen25vl} & \rktwo{80.77} & 45.90 & \rkfour{27.42} & \rkfour{73.33} & 90.33 & 57.56 & 90.66 & 28.11 & 34.41 & \rktwo{78.03} & 58.49 & 16.70 & 68.50 & \rkone{70.04} & 48.46 & \rkthree{52.61} & 77.80 & 14.77 & 57.26 & 68.76 & 57.54 \\
InternVL3~\cite{internvl3} & \rkone{82.69} & 44.81 & \rkone{32.26} & \rkthree{75.56} & 88.96 & 51.26 & 87.15 & 27.31 & 33.26 & 70.42 & 59.35 & 15.42 & 67.89 & 57.49 & 49.67 & 51.30 & 70.46 & 9.45 & 53.72 & 72.09 & 54.86 \\
LLaVA-OV-1.5~\cite{llavaov15} & 73.08 & 36.61 & \rkfour{27.42} & 71.11 & 88.17 & 51.26 & 90.07 & 28.51 & \rkthree{41.57} & \rktwo{78.03} & 57.42 & 18.42 & 59.63 & 59.91 & 48.90 & 47.61 & 76.25 & 10.75 & 52.75 & 70.93 & 55.22 \\
\midrule
\multicolumn{22}{@{}l}{\textbf{\textit{Remote Sensing MLLMs}}} \\
SkySenseGPT~\cite{skysensegpt} & \rkfour{76.92} & 28.96 & \rkfour{27.42} & 71.11 & 80.09 & 39.50 & 81.75 & 18.47 & 24.71 & 67.04 & 48.17 & 10.28 & 67.58 & 50.07 & 29.34 & 41.74 & 62.55 & 5.21 & 45.91 & 62.87 & 46.09 \\
EarthDial~\cite{earthdial} & 51.92 & 28.96 & 19.35 & 60.00 & 80.55 & 38.24 & 77.23 & 14.46 & 17.78 & 60.85 & 39.35 & 2.14 & 45.87 & 54.35 & 36.81 & 37.39 & 50.58 & 6.84 & 42.74 & 58.00 & 43.02 \\
GeoZero~\cite{geozero} & 50.00 & 35.52 & \rkfour{27.42} & 68.89 & 84.64 & 25.63 & 74.16 & 29.32 & 23.56 & 62.25 & 62.15 & 16.06 & 55.66 & 67.48 & 52.64 & 44.57 & 74.13 & 7.60 & 62.15 & 60.18 & 51.88 \\
RemoteReasoner~\cite{remotereasoner} & 71.15 & 32.79 & 25.81 & 71.11 & 85.67 & 15.13 & 56.35 & 18.88 & 24.48 & 56.62 & 36.77 & 0.64 & 49.24 & 25.11 & 28.68 & 12.61 & 41.89 & 4.34 & 44.44 & 41.49 & 36.06 \\
Geo-R1~\cite{geor1} & 30.77 & 22.40 & 14.52 & 60.00 & 81.11 & 38.66 & 54.16 & 16.87 & 13.39 & 9.86 & 47.74 & 1.28 & 30.89 & 35.24 & 41.10 & 21.52 & 58.69 & 2.71 & 50.31 & 29.83 & 35.63 \\
RS-EoT~\cite{rseot} & \rkone{82.69} & 37.70 & \rkfour{27.42} & \rkfour{73.33} & 83.85 & 41.60 & 67.45 & 22.89 & 26.79 & 67.32 & 53.12 & 4.28 & 65.44 & 59.20 & 47.03 & 41.96 & 68.92 & 7.49 & 59.46 & 66.20 & 50.22 \\
\midrule
\multicolumn{22}{@{}l}{\textbf{\textit{UHR Methods, Trained}}} \\
Coarse-to-Fine~\cite{lrsvqa} & \rktwo{80.77} & 33.88 & 22.58 & \rkfour{73.33} & 85.55 & 35.71 & 88.76 & 19.68 & 19.63 & 68.73 & 48.17 & 5.35 & 55.35 & 24.11 & 35.27 & 30.22 & 60.23 & 9.77 & 42.12 & 63.25 & 44.54 \\
Chain-of-Focus~\cite{chainoffocus} & 71.15 & 35.25 & \rkthree{29.03} & \rktwo{77.78} & 88.62 & 43.70 & 76.79 & 24.10 & 38.11 & 66.20 & 63.66 & 7.07 & 66.36 & 63.91 & 48.79 & 42.17 & 76.06 & 10.42 & 57.51 & 68.25 & 53.56 \\
VLM-R3~\cite{vlmr3} & \rkthree{78.85} & 40.98 & \rkfour{27.42} & \rktwo{77.78} & \rktwo{91.58} & 49.16 & \rkthree{92.26} & 21.69 & 34.18 & 66.20 & 54.62 & 7.49 & 65.75 & \rkfour{69.19} & 46.26 & \rktwo{54.78} & 76.64 & 6.95 & 56.90 & 68.12 & 55.01 \\
ZoomEarth~\cite{zoomearth} & 57.69 & 17.49 & \rktwo{30.65} & 57.78 & 83.39 & 33.19 & 86.57 & 22.09 & 28.64 & 64.23 & 60.22 & \rkone{24.41} & 57.80 & 68.62 & 48.57 & \rkfour{52.17} & 69.50 & 7.49 & 61.17 & 67.73 & 52.98 \\
GeoEyes~\cite{geoeyes} & 65.38 & 28.14 & 25.81 & 46.67 & 86.80 & 39.08 & 79.56 & 17.67 & 18.94 & 63.66 & 41.08 & 7.49 & 44.65 & 47.50 & 38.79 & 22.83 & 57.53 & 5.65 & 43.35 & 49.81 & 42.98 \\
Q-Zoom~\cite{qzoom} & \rktwo{80.77} & 40.98 & \rkfour{27.42} & \rktwo{77.78} & 90.44 & 54.62 & \rkone{94.60} & 27.71 & 38.34 & 75.49 & 60.22 & 11.56 & 66.67 & 66.33 & 50.33 & 48.91 & 73.17 & 13.36 & 59.95 & 72.22 & 57.29 \\
\midrule
\multicolumn{22}{@{}l}{\textbf{\textit{UHR Methods, Training-Free}}} \\
ZoomEye~\cite{zoomeye} & \rkfour{76.92} & 45.90 & \rkfour{27.42} & \rkfour{73.33} & \rkthree{91.24} & \rkone{63.03} & 88.61 & \rkfour{36.55} & \rkthree{41.57} & \rktwo{78.03} & 65.81 & 17.56 & \rktwo{71.56} & 67.48 & \rkthree{56.70} & 46.30 & \rkthree{78.57} & \rkfour{16.40} & \rkthree{65.69} & \rkthree{75.42} & \rkthree{60.35} \\
ViCrop~\cite{vicrop} & \rkthree{78.85} & \rkfour{48.36} & \rkfour{27.42} & \rktwo{77.78} & 89.87 & 57.14 & 87.74 & \rkone{39.36} & 36.72 & \rktwo{78.03} & \rkone{71.83} & \rkfour{21.41} & \rkfour{69.72} & 62.48 & \rkfour{55.49} & 45.65 & 73.55 & \rktwo{17.26} & 62.03 & 72.60 & 59.18 \\
Zoom-Refine~\cite{zoomrefine} & \rkfour{76.92} & 44.81 & \rkfour{27.42} & \rkone{80.00} & \rkfour{90.78} & 51.26 & 88.76 & 32.13 & \rktwo{42.49} & 72.68 & \rktwo{71.18} & \rkthree{21.84} & 67.28 & 67.90 & 54.07 & 49.78 & 76.45 & 15.85 & \rkfour{63.74} & \rkfour{74.26} & 59.60 \\
ZoomSearch~\cite{zoomsearch} & 69.23 & 34.15 & 25.81 & 64.44 & 78.38 & 50.00 & 82.48 & 23.69 & 35.33 & 72.96 & 63.87 & 17.56 & \rkthree{70.64} & 61.34 & 51.54 & 44.13 & \rkfour{78.19} & 14.01 & 61.66 & 72.86 & 55.17 \\
HiDe~\cite{hide} & \rkthree{78.85} & \rktwo{49.45} & \rkfour{27.42} & \rktwo{77.78} & 90.67 & \rkfour{59.24} & 89.05 & \rktwo{38.96} & 36.95 & \rkone{78.31} & 69.68 & 17.99 & 69.42 & 67.48 & \rkone{58.35} & 46.74 & 77.03 & \rkthree{16.61} & \rktwo{66.54} & \rktwo{76.44} & \rktwo{60.66} \\
AttWarp~\cite{attwarp} & \rktwo{80.77} & \rkone{50.82} & \rkfour{27.42} & \rktwo{77.78} & \rkthree{91.24} & \rktwo{62.18} & 88.18 & 33.33 & 36.26 & \rkthree{77.18} & \rkthree{70.54} & \rktwo{23.77} & 67.89 & 67.62 & 54.40 & 47.83 & \rkthree{78.57} & 15.31 & 63.25 & 73.11 & \rkfour{59.94} \\
WeaveEarth~\cite{weaveearth} & \rkthree{78.85} & \rkthree{48.63} & \rktwo{30.65} & 71.11 & 89.76 & 47.48 & 82.77 & 30.52 & 27.94 & \rkfour{76.90} & 66.67 & 6.21 & 62.08 & \rkone{70.04} & 55.16 & \rkone{55.65} & \rkone{79.92} & 6.95 & \rkone{67.77} & 69.65 & 57.29 \\
\midrule
\multicolumn{1}{@{}>{\columncolor{oursrow}[0pt][\tabcolsep]}l}{\textbf{\method} (Ours)} & \multicolumn{1}{>{\columncolor{oursrow}}c}{\rkfour{76.92}} & \multicolumn{1}{>{\columncolor{oursrow}}c}{46.72} & \multicolumn{1}{>{\columncolor{oursrow}}c}{\rkfour{27.42}} & \multicolumn{1}{>{\columncolor{oursrow}}c}{71.11} & \multicolumn{1}{>{\columncolor{oursrow}}c}{\rkone{92.04}} & \multicolumn{1}{>{\columncolor{oursrow}}c}{\rkthree{59.66}} & \multicolumn{1}{>{\columncolor{oursrow}}c}{\rkfour{90.80}} & \multicolumn{1}{>{\columncolor{oursrow}}c}{\rkthree{38.15}} & \multicolumn{1}{>{\columncolor{oursrow}}c}{37.88} & \multicolumn{1}{>{\columncolor{oursrow}}c}{\rktwo{78.03}} & \multicolumn{1}{>{\columncolor{oursrow}}c}{\rkfour{70.11}} & \multicolumn{1}{>{\columncolor{oursrow}}c}{19.70} & \multicolumn{1}{>{\columncolor{oursrow}}c}{\rkone{75.54}} & \multicolumn{1}{>{\columncolor{oursrow}}c}{\rktwo{69.90}} & \multicolumn{1}{>{\columncolor{oursrow}}c}{\rktwo{58.13}} & \multicolumn{1}{>{\columncolor{oursrow}}c}{48.48} & \multicolumn{1}{>{\columncolor{oursrow}}c}{\rktwo{79.73}} & \multicolumn{1}{>{\columncolor{oursrow}}c}{\rkone{19.22}} & \multicolumn{1}{>{\columncolor{oursrow}}c}{\rktwo{66.54}} & \multicolumn{1}{>{\columncolor{oursrow}}c}{\rkone{76.95}} & \multicolumn{1}{>{\columncolor{oursrow}[\tabcolsep][0pt]}c@{}}{\rkone{61.76}} \\
\bottomrule
\end{tabular}}%
\addtolength{\tabcolsep}{\dimexpr(\linewidth-\wd0)/42\relax}\fi%
\begin{adjustbox}{max width=\linewidth}
\begin{tabular}{@{}lccccccccccccccccccccc@{}}
\toprule
& \multicolumn{7}{c}{Global} & \multicolumn{6}{c}{Region} & \multicolumn{7}{c}{Object} & \\
\cmidrule(lr){2-8}\cmidrule(lr){9-14}\cmidrule(lr){15-21}
Method & Attr. & Count & Func. & Loc. & Scene & Season & U/R & Count & Cat. & Exist. & Feat. & Func. & Status & Cat. & Color & Func. & Mat. & Pos. & Shape & State & Avg. \\
\midrule
\multicolumn{22}{@{}l}{\textbf{\textit{General MLLMs, Direct Answer}}} \\
IXC-2.5~\cite{ixc25} & \rkthree{78.85} & 30.33 & \rkfour{27.42} & \rkone{80.00} & 85.78 & 56.72 & \rkthree{92.26} & 20.08 & 35.33 & 70.70 & 56.77 & 10.49 & 62.08 & 58.49 & 47.25 & 46.52 & 74.52 & 10.10 & 55.31 & 70.29 & 53.74 \\
Qwen2-VL~\cite{qwen2vl} & 75.00 & 34.15 & \rkthree{29.03} & 71.11 & 90.44 & 53.78 & 88.91 & 26.51 & \rkfour{40.18} & 75.21 & 51.61 & 16.27 & 62.39 & 66.62 & 47.58 & \rkfour{52.17} & 69.50 & 8.79 & 54.58 & 70.04 & 54.94 \\
Qwen2.5-VL-7B~\cite{qwen25vl} & \rkfour{76.92} & 40.16 & \rkfour{27.42} & \rktwo{77.78} & 89.87 & 56.72 & \rktwo{93.14} & 25.70 & \rkone{43.42} & 65.63 & 56.99 & 11.99 & 64.83 & \rkthree{69.33} & 48.46 & 50.00 & 71.24 & 10.86 & 54.33 & 67.86 & 55.69 \\
Qwen2.5-VL-32B~\cite{qwen25vl} & \rktwo{80.77} & 45.90 & \rkfour{27.42} & \rkfour{73.33} & 90.33 & 57.56 & 90.66 & 28.11 & 34.41 & \rktwo{78.03} & 58.49 & 16.70 & 68.50 & \rkone{70.04} & 48.46 & \rkthree{52.61} & 77.80 & 14.77 & 57.26 & 68.76 & 57.54 \\
InternVL3~\cite{internvl3} & \rkone{82.69} & 44.81 & \rkone{32.26} & \rkthree{75.56} & 88.96 & 51.26 & 87.15 & 27.31 & 33.26 & 70.42 & 59.35 & 15.42 & 67.89 & 57.49 & 49.67 & 51.30 & 70.46 & 9.45 & 53.72 & 72.09 & 54.86 \\
LLaVA-OV-1.5~\cite{llavaov15} & 73.08 & 36.61 & \rkfour{27.42} & 71.11 & 88.17 & 51.26 & 90.07 & 28.51 & \rkthree{41.57} & \rktwo{78.03} & 57.42 & 18.42 & 59.63 & 59.91 & 48.90 & 47.61 & 76.25 & 10.75 & 52.75 & 70.93 & 55.22 \\
\midrule
\multicolumn{22}{@{}l}{\textbf{\textit{Remote Sensing MLLMs}}} \\
SkySenseGPT~\cite{skysensegpt} & \rkfour{76.92} & 28.96 & \rkfour{27.42} & 71.11 & 80.09 & 39.50 & 81.75 & 18.47 & 24.71 & 67.04 & 48.17 & 10.28 & 67.58 & 50.07 & 29.34 & 41.74 & 62.55 & 5.21 & 45.91 & 62.87 & 46.09 \\
EarthDial~\cite{earthdial} & 51.92 & 28.96 & 19.35 & 60.00 & 80.55 & 38.24 & 77.23 & 14.46 & 17.78 & 60.85 & 39.35 & 2.14 & 45.87 & 54.35 & 36.81 & 37.39 & 50.58 & 6.84 & 42.74 & 58.00 & 43.02 \\
GeoZero~\cite{geozero} & 50.00 & 35.52 & \rkfour{27.42} & 68.89 & 84.64 & 25.63 & 74.16 & 29.32 & 23.56 & 62.25 & 62.15 & 16.06 & 55.66 & 67.48 & 52.64 & 44.57 & 74.13 & 7.60 & 62.15 & 60.18 & 51.88 \\
RemoteReasoner~\cite{remotereasoner} & 71.15 & 32.79 & 25.81 & 71.11 & 85.67 & 15.13 & 56.35 & 18.88 & 24.48 & 56.62 & 36.77 & 0.64 & 49.24 & 25.11 & 28.68 & 12.61 & 41.89 & 4.34 & 44.44 & 41.49 & 36.06 \\
Geo-R1~\cite{geor1} & 30.77 & 22.40 & 14.52 & 60.00 & 81.11 & 38.66 & 54.16 & 16.87 & 13.39 & 9.86 & 47.74 & 1.28 & 30.89 & 35.24 & 41.10 & 21.52 & 58.69 & 2.71 & 50.31 & 29.83 & 35.63 \\
RS-EoT~\cite{rseot} & \rkone{82.69} & 37.70 & \rkfour{27.42} & \rkfour{73.33} & 83.85 & 41.60 & 67.45 & 22.89 & 26.79 & 67.32 & 53.12 & 4.28 & 65.44 & 59.20 & 47.03 & 41.96 & 68.92 & 7.49 & 59.46 & 66.20 & 50.22 \\
\midrule
\multicolumn{22}{@{}l}{\textbf{\textit{UHR Methods, Trained}}} \\
Coarse-to-Fine~\cite{lrsvqa} & \rktwo{80.77} & 33.88 & 22.58 & \rkfour{73.33} & 85.55 & 35.71 & 88.76 & 19.68 & 19.63 & 68.73 & 48.17 & 5.35 & 55.35 & 24.11 & 35.27 & 30.22 & 60.23 & 9.77 & 42.12 & 63.25 & 44.54 \\
Chain-of-Focus~\cite{chainoffocus} & 71.15 & 35.25 & \rkthree{29.03} & \rktwo{77.78} & 88.62 & 43.70 & 76.79 & 24.10 & 38.11 & 66.20 & 63.66 & 7.07 & 66.36 & 63.91 & 48.79 & 42.17 & 76.06 & 10.42 & 57.51 & 68.25 & 53.56 \\
VLM-R3~\cite{vlmr3} & \rkthree{78.85} & 40.98 & \rkfour{27.42} & \rktwo{77.78} & \rktwo{91.58} & 49.16 & \rkthree{92.26} & 21.69 & 34.18 & 66.20 & 54.62 & 7.49 & 65.75 & \rkfour{69.19} & 46.26 & \rktwo{54.78} & 76.64 & 6.95 & 56.90 & 68.12 & 55.01 \\
ZoomEarth~\cite{zoomearth} & 57.69 & 17.49 & \rktwo{30.65} & 57.78 & 83.39 & 33.19 & 86.57 & 22.09 & 28.64 & 64.23 & 60.22 & \rkone{24.41} & 57.80 & 68.62 & 48.57 & \rkfour{52.17} & 69.50 & 7.49 & 61.17 & 67.73 & 52.98 \\
GeoEyes~\cite{geoeyes} & 65.38 & 28.14 & 25.81 & 46.67 & 86.80 & 39.08 & 79.56 & 17.67 & 18.94 & 63.66 & 41.08 & 7.49 & 44.65 & 47.50 & 38.79 & 22.83 & 57.53 & 5.65 & 43.35 & 49.81 & 42.98 \\
Q-Zoom~\cite{qzoom} & \rktwo{80.77} & 40.98 & \rkfour{27.42} & \rktwo{77.78} & 90.44 & 54.62 & \rkone{94.60} & 27.71 & 38.34 & 75.49 & 60.22 & 11.56 & 66.67 & 66.33 & 50.33 & 48.91 & 73.17 & 13.36 & 59.95 & 72.22 & 57.29 \\
\midrule
\multicolumn{22}{@{}l}{\textbf{\textit{UHR Methods, Training-Free}}} \\
ZoomEye~\cite{zoomeye} & \rkfour{76.92} & 45.90 & \rkfour{27.42} & \rkfour{73.33} & \rkthree{91.24} & \rkone{63.03} & 88.61 & \rkfour{36.55} & \rkthree{41.57} & \rktwo{78.03} & 65.81 & 17.56 & \rktwo{71.56} & 67.48 & \rkthree{56.70} & 46.30 & \rkthree{78.57} & \rkfour{16.40} & \rkthree{65.69} & \rkthree{75.42} & \rkthree{60.35} \\
ViCrop~\cite{vicrop} & \rkthree{78.85} & \rkfour{48.36} & \rkfour{27.42} & \rktwo{77.78} & 89.87 & 57.14 & 87.74 & \rkone{39.36} & 36.72 & \rktwo{78.03} & \rkone{71.83} & \rkfour{21.41} & \rkfour{69.72} & 62.48 & \rkfour{55.49} & 45.65 & 73.55 & \rktwo{17.26} & 62.03 & 72.60 & 59.18 \\
Zoom-Refine~\cite{zoomrefine} & \rkfour{76.92} & 44.81 & \rkfour{27.42} & \rkone{80.00} & \rkfour{90.78} & 51.26 & 88.76 & 32.13 & \rktwo{42.49} & 72.68 & \rktwo{71.18} & \rkthree{21.84} & 67.28 & 67.90 & 54.07 & 49.78 & 76.45 & 15.85 & \rkfour{63.74} & \rkfour{74.26} & 59.60 \\
ZoomSearch~\cite{zoomsearch} & 69.23 & 34.15 & 25.81 & 64.44 & 78.38 & 50.00 & 82.48 & 23.69 & 35.33 & 72.96 & 63.87 & 17.56 & \rkthree{70.64} & 61.34 & 51.54 & 44.13 & \rkfour{78.19} & 14.01 & 61.66 & 72.86 & 55.17 \\
HiDe~\cite{hide} & \rkthree{78.85} & \rktwo{49.45} & \rkfour{27.42} & \rktwo{77.78} & 90.67 & \rkfour{59.24} & 89.05 & \rktwo{38.96} & 36.95 & \rkone{78.31} & 69.68 & 17.99 & 69.42 & 67.48 & \rkone{58.35} & 46.74 & 77.03 & \rkthree{16.61} & \rktwo{66.54} & \rktwo{76.44} & \rktwo{60.66} \\
AttWarp~\cite{attwarp} & \rktwo{80.77} & \rkone{50.82} & \rkfour{27.42} & \rktwo{77.78} & \rkthree{91.24} & \rktwo{62.18} & 88.18 & 33.33 & 36.26 & \rkthree{77.18} & \rkthree{70.54} & \rktwo{23.77} & 67.89 & 67.62 & 54.40 & 47.83 & \rkthree{78.57} & 15.31 & 63.25 & 73.11 & \rkfour{59.94} \\
WeaveEarth~\cite{weaveearth} & \rkthree{78.85} & \rkthree{48.63} & \rktwo{30.65} & 71.11 & 89.76 & 47.48 & 82.77 & 30.52 & 27.94 & \rkfour{76.90} & 66.67 & 6.21 & 62.08 & \rkone{70.04} & 55.16 & \rkone{55.65} & \rkone{79.92} & 6.95 & \rkone{67.77} & 69.65 & 57.29 \\
\midrule
\multicolumn{1}{@{}>{\columncolor{oursrow}[0pt][\tabcolsep]}l}{\textbf{\method} (Ours)} & \multicolumn{1}{>{\columncolor{oursrow}}c}{\rkfour{76.92}} & \multicolumn{1}{>{\columncolor{oursrow}}c}{46.72} & \multicolumn{1}{>{\columncolor{oursrow}}c}{\rkfour{27.42}} & \multicolumn{1}{>{\columncolor{oursrow}}c}{71.11} & \multicolumn{1}{>{\columncolor{oursrow}}c}{\rkone{92.04}} & \multicolumn{1}{>{\columncolor{oursrow}}c}{\rkthree{59.66}} & \multicolumn{1}{>{\columncolor{oursrow}}c}{\rkfour{90.80}} & \multicolumn{1}{>{\columncolor{oursrow}}c}{\rkthree{38.15}} & \multicolumn{1}{>{\columncolor{oursrow}}c}{37.88} & \multicolumn{1}{>{\columncolor{oursrow}}c}{\rktwo{78.03}} & \multicolumn{1}{>{\columncolor{oursrow}}c}{\rkfour{70.11}} & \multicolumn{1}{>{\columncolor{oursrow}}c}{19.70} & \multicolumn{1}{>{\columncolor{oursrow}}c}{\rkone{75.54}} & \multicolumn{1}{>{\columncolor{oursrow}}c}{\rktwo{69.90}} & \multicolumn{1}{>{\columncolor{oursrow}}c}{\rktwo{58.13}} & \multicolumn{1}{>{\columncolor{oursrow}}c}{48.48} & \multicolumn{1}{>{\columncolor{oursrow}}c}{\rktwo{79.73}} & \multicolumn{1}{>{\columncolor{oursrow}}c}{\rkone{19.22}} & \multicolumn{1}{>{\columncolor{oursrow}}c}{\rktwo{66.54}} & \multicolumn{1}{>{\columncolor{oursrow}}c}{\rkone{76.95}} & \multicolumn{1}{>{\columncolor{oursrow}[\tabcolsep][0pt]}c@{}}{\rkone{61.76}} \\
\bottomrule
\end{tabular}
\end{adjustbox}
\tablenote{\textwidth}{Global categories are attribute (Attr.), counting (Count), function (Func.), localization (Loc.), scene type (Scene), season, and urban or rural (U/R). Region categories are counting (Count), object category (Cat.), object existence (Exist.), other visual features (Feat.), region function (Func.), and region status (Status). Object categories are category refinement (Cat.), color or pattern (Color), function or usage (Func.), material or surface (Mat.), relative position or context (Pos.), shape or structure (Shape), and state, motion, or activity (State). Avg.\ is the accuracy over all questions of the three levels. \rklegend{}}
\end{table*}

\begin{table*}[t]
\centering
\caption{Results on LRS-VQA by its eight question categories~\cite{lrsvqa} (accuracy, \%).}
\label{tab:main_lrsvqa}
\fontsize{7.5}{8.8}\selectfont
\setlength{\tabcolsep}{4pt}
\renewcommand{\arraystretch}{1.0}
\sbox0{\setlength{\tabcolsep}{0pt}\begin{tabular}{@{}llcccccccccccc@{}}
\toprule
Method & Venue & MS & TF & R/U & Count & Reas. & Stat. & Cat. & Shape & Color & Bkg. & AA & Avg. \\
\midrule
\multicolumn{14}{@{}l}{\textbf{\textit{General MLLMs, Direct Answer}}} \\
IXC-2.5~\cite{ixc25} & arXiv 2024 & 7B & \xmark & 53.59 & 14.10 & 22.00 & 14.80 & 19.86 & 16.38 & 49.41 & 15.51 & 25.71 & 26.80 \\
Qwen2-VL~\cite{qwen2vl} & arXiv 2024 & 7B & \xmark & 59.19 & \rkfour{18.68} & 20.60 & 9.40 & 19.86 & 12.20 & 47.06 & \rkfour{19.18} & 25.77 & 26.95 \\
Qwen2.5-VL~\cite{qwen25vl} & arXiv 2025 & 7B & \xmark & 49.52 & 14.43 & 19.70 & 12.40 & 17.83 & 15.25 & 51.90 & 18.37 & 24.93 & 25.46 \\
Qwen2.5-VL~\cite{qwen25vl} & arXiv 2025 & 32B & \xmark & 56.31 & 14.85 & 22.80 & \rkone{22.20} & \rkthree{24.01} & 17.40 & 50.98 & 18.78 & 28.42 & 29.46 \\
InternVL3~\cite{internvl3} & arXiv 2025 & 8B & \xmark & 56.39 & 17.93 & 19.60 & 13.60 & 14.99 & 14.35 & 50.98 & 10.61 & 24.81 & 26.51 \\
LLaVA-OV-1.5~\cite{llavaov15} & arXiv 2025 & 8B & \xmark & 55.27 & \rktwo{20.02} & 22.50 & 9.50 & 18.24 & 13.45 & 46.93 & \rkfour{19.18} & 25.64 & 26.69 \\
\midrule
\multicolumn{14}{@{}l}{\textbf{\textit{Remote Sensing MLLMs}}} \\
SkySenseGPT~\cite{skysensegpt} & arXiv 2024 & 7B & \xmark & \rktwo{62.94} & 10.51 & 16.50 & 10.20 & 13.68 & 23.95 & 22.48 & 8.16 & 21.05 & 23.46 \\
EarthDial~\cite{earthdial} & CVPR 2025 & 4B & \xmark & 50.64 & 10.93 & 15.50 & 8.80 & 11.14 & 5.54 & 36.47 & 7.35 & 18.30 & 19.96 \\
GeoZero~\cite{geozero} & arXiv 2025 & 8B & \xmark & 46.01 & \rkthree{19.35} & 21.00 & \rktwo{20.70} & 16.11 & \rktwo{38.87} & 48.24 & 13.47 & 27.97 & 29.05 \\
RemoteReasoner~\cite{remotereasoner} & AAAI 2026 & 7B & \xmark & 44.25 & 6.01 & 10.90 & 2.10 & 9.42 & 1.81 & 21.05 & 5.31 & 12.61 & 14.17 \\
Geo-R1~\cite{geor1} & ICML 2026 & 7B & \xmark & 50.00 & 6.59 & 9.50 & 4.60 & 2.43 & 27.12 & 32.03 & 2.86 & 16.89 & 18.57 \\
RS-EoT~\cite{rseot} & CVPR 2026 & 7B & \xmark & 45.21 & 18.18 & 18.00 & 10.50 & 11.96 & \rkfour{34.92} & 38.30 & 11.02 & 23.51 & 24.76 \\
\midrule
\multicolumn{14}{@{}l}{\textbf{\textit{UHR Methods, Trained}}} \\
Coarse-to-Fine~\cite{lrsvqa} & ICCV 2025 & 7B & \xmark & 52.56 & \rkone{27.61} & 18.10 & 13.80 & 14.59 & 13.67 & 44.05 & 14.29 & 24.83 & 26.52 \\
Chain-of-Focus~\cite{chainoffocus} & arXiv 2025 & 7B & \xmark & 49.20 & 16.85 & 22.30 & 12.60 & 18.84 & 34.80 & 45.88 & 18.37 & 27.36 & 28.05 \\
VLM-R3~\cite{vlmr3} & NeurIPS 2025 & 7B & \xmark & 52.48 & 18.43 & 16.00 & 5.10 & 12.06 & 27.91 & 49.54 & 8.57 & 23.76 & 25.30 \\
ZoomEarth~\cite{zoomearth} & CVPR 2026 & 3B & \xmark & 37.46 & 14.43 & 16.80 & 9.00 & 12.06 & \rkthree{37.06} & 27.97 & 9.80 & 20.57 & 21.61 \\
GeoEyes~\cite{geoeyes} & arXiv 2026 & 7B & \xmark & 54.47 & 8.67 & 11.40 & 7.80 & 11.14 & 26.78 & 30.59 & 6.53 & 19.67 & 21.48 \\
Q-Zoom~\cite{qzoom} & TPAMI 2026 & 7B & \xmark & 51.92 & 15.60 & 20.90 & 14.70 & 17.53 & 11.86 & 55.29 & 17.14 & 25.62 & 26.40 \\
\midrule
\multicolumn{14}{@{}l}{\textbf{\textit{UHR Methods, Training-Free}}} \\
ZoomEye~\cite{zoomeye} & EMNLP 2025 & 8B & \cmark & \rkthree{60.86} & 18.10 & \rktwo{25.20} & 15.30 & \rkone{24.62} & 22.82 & \rkfour{55.69} & 18.37 & \rktwo{30.12} & \rktwo{31.37} \\
ViCrop~\cite{vicrop} & ICLR 2025 & 8B & \cmark & 59.03 & 17.51 & \rkfour{23.70} & \rkthree{19.80} & 20.16 & 28.36 & 55.29 & 16.73 & \rkfour{30.07} & \rkthree{31.34} \\
Zoom-Refine~\cite{zoomrefine} & arXiv 2025 & 8B & \cmark & 59.74 & 12.26 & 20.10 & 17.70 & 17.83 & 31.75 & 49.93 & 14.69 & 28.00 & 29.29 \\
ZoomSearch~\cite{zoomsearch} & arXiv 2025 & 8B & \cmark & 53.43 & 11.18 & \rkone{26.10} & 17.90 & \rktwo{24.52} & 25.88 & 49.93 & \rkone{24.08} & 29.13 & 29.39 \\
HiDe~\cite{hide} & ICML 2026 & 8B & \cmark & 56.87 & 13.34 & \rkthree{25.10} & 15.80 & 22.70 & 31.64 & \rkthree{55.82} & \rkthree{19.59} & \rkthree{30.11} & 30.82 \\
AttWarp~\cite{attwarp} & ICLR 2026 & 8B & \cmark & 59.50 & 15.43 & 22.50 & 16.80 & 19.15 & 28.25 & \rkone{57.52} & 16.73 & 29.49 & 30.59 \\
WeaveEarth~\cite{weaveearth} & ACM MM 2026 & 8B & \cmark & \rkone{64.70} & 11.43 & 18.20 & 15.10 & 17.02 & \rkone{44.29} & 54.12 & 11.43 & 29.54 & \rkfour{31.12} \\
\midrule
\rowcolor{oursrow} \textbf{\method} & Ours & 8B & \cmark & \rkfour{59.90} & 15.51 & 23.60 & \rkfour{19.70} & \rkfour{22.80} & 30.51 & \rktwo{56.34} & \rktwo{20.82} & \rkone{31.15} & \rkone{31.99} \\
\bottomrule
\end{tabular}}%
\ifdim\wd0>\linewidth\typeout{CVPRLAYOUT TOO WIDE tab9_supp_lrsvqa}\setlength{\tabcolsep}{0pt}\else\setlength{\tabcolsep}{\dimexpr(\linewidth-\wd0)/26\relax}%
\sbox0{\begin{tabular}{@{}llcccccccccccc@{}}
\toprule
Method & Venue & MS & TF & R/U & Count & Reas. & Stat. & Cat. & Shape & Color & Bkg. & AA & Avg. \\
\midrule
\multicolumn{14}{@{}l}{\textbf{\textit{General MLLMs, Direct Answer}}} \\
IXC-2.5~\cite{ixc25} & arXiv 2024 & 7B & \xmark & 53.59 & 14.10 & 22.00 & 14.80 & 19.86 & 16.38 & 49.41 & 15.51 & 25.71 & 26.80 \\
Qwen2-VL~\cite{qwen2vl} & arXiv 2024 & 7B & \xmark & 59.19 & \rkfour{18.68} & 20.60 & 9.40 & 19.86 & 12.20 & 47.06 & \rkfour{19.18} & 25.77 & 26.95 \\
Qwen2.5-VL~\cite{qwen25vl} & arXiv 2025 & 7B & \xmark & 49.52 & 14.43 & 19.70 & 12.40 & 17.83 & 15.25 & 51.90 & 18.37 & 24.93 & 25.46 \\
Qwen2.5-VL~\cite{qwen25vl} & arXiv 2025 & 32B & \xmark & 56.31 & 14.85 & 22.80 & \rkone{22.20} & \rkthree{24.01} & 17.40 & 50.98 & 18.78 & 28.42 & 29.46 \\
InternVL3~\cite{internvl3} & arXiv 2025 & 8B & \xmark & 56.39 & 17.93 & 19.60 & 13.60 & 14.99 & 14.35 & 50.98 & 10.61 & 24.81 & 26.51 \\
LLaVA-OV-1.5~\cite{llavaov15} & arXiv 2025 & 8B & \xmark & 55.27 & \rktwo{20.02} & 22.50 & 9.50 & 18.24 & 13.45 & 46.93 & \rkfour{19.18} & 25.64 & 26.69 \\
\midrule
\multicolumn{14}{@{}l}{\textbf{\textit{Remote Sensing MLLMs}}} \\
SkySenseGPT~\cite{skysensegpt} & arXiv 2024 & 7B & \xmark & \rktwo{62.94} & 10.51 & 16.50 & 10.20 & 13.68 & 23.95 & 22.48 & 8.16 & 21.05 & 23.46 \\
EarthDial~\cite{earthdial} & CVPR 2025 & 4B & \xmark & 50.64 & 10.93 & 15.50 & 8.80 & 11.14 & 5.54 & 36.47 & 7.35 & 18.30 & 19.96 \\
GeoZero~\cite{geozero} & arXiv 2025 & 8B & \xmark & 46.01 & \rkthree{19.35} & 21.00 & \rktwo{20.70} & 16.11 & \rktwo{38.87} & 48.24 & 13.47 & 27.97 & 29.05 \\
RemoteReasoner~\cite{remotereasoner} & AAAI 2026 & 7B & \xmark & 44.25 & 6.01 & 10.90 & 2.10 & 9.42 & 1.81 & 21.05 & 5.31 & 12.61 & 14.17 \\
Geo-R1~\cite{geor1} & ICML 2026 & 7B & \xmark & 50.00 & 6.59 & 9.50 & 4.60 & 2.43 & 27.12 & 32.03 & 2.86 & 16.89 & 18.57 \\
RS-EoT~\cite{rseot} & CVPR 2026 & 7B & \xmark & 45.21 & 18.18 & 18.00 & 10.50 & 11.96 & \rkfour{34.92} & 38.30 & 11.02 & 23.51 & 24.76 \\
\midrule
\multicolumn{14}{@{}l}{\textbf{\textit{UHR Methods, Trained}}} \\
Coarse-to-Fine~\cite{lrsvqa} & ICCV 2025 & 7B & \xmark & 52.56 & \rkone{27.61} & 18.10 & 13.80 & 14.59 & 13.67 & 44.05 & 14.29 & 24.83 & 26.52 \\
Chain-of-Focus~\cite{chainoffocus} & arXiv 2025 & 7B & \xmark & 49.20 & 16.85 & 22.30 & 12.60 & 18.84 & 34.80 & 45.88 & 18.37 & 27.36 & 28.05 \\
VLM-R3~\cite{vlmr3} & NeurIPS 2025 & 7B & \xmark & 52.48 & 18.43 & 16.00 & 5.10 & 12.06 & 27.91 & 49.54 & 8.57 & 23.76 & 25.30 \\
ZoomEarth~\cite{zoomearth} & CVPR 2026 & 3B & \xmark & 37.46 & 14.43 & 16.80 & 9.00 & 12.06 & \rkthree{37.06} & 27.97 & 9.80 & 20.57 & 21.61 \\
GeoEyes~\cite{geoeyes} & arXiv 2026 & 7B & \xmark & 54.47 & 8.67 & 11.40 & 7.80 & 11.14 & 26.78 & 30.59 & 6.53 & 19.67 & 21.48 \\
Q-Zoom~\cite{qzoom} & TPAMI 2026 & 7B & \xmark & 51.92 & 15.60 & 20.90 & 14.70 & 17.53 & 11.86 & 55.29 & 17.14 & 25.62 & 26.40 \\
\midrule
\multicolumn{14}{@{}l}{\textbf{\textit{UHR Methods, Training-Free}}} \\
ZoomEye~\cite{zoomeye} & EMNLP 2025 & 8B & \cmark & \rkthree{60.86} & 18.10 & \rktwo{25.20} & 15.30 & \rkone{24.62} & 22.82 & \rkfour{55.69} & 18.37 & \rktwo{30.12} & \rktwo{31.37} \\
ViCrop~\cite{vicrop} & ICLR 2025 & 8B & \cmark & 59.03 & 17.51 & \rkfour{23.70} & \rkthree{19.80} & 20.16 & 28.36 & 55.29 & 16.73 & \rkfour{30.07} & \rkthree{31.34} \\
Zoom-Refine~\cite{zoomrefine} & arXiv 2025 & 8B & \cmark & 59.74 & 12.26 & 20.10 & 17.70 & 17.83 & 31.75 & 49.93 & 14.69 & 28.00 & 29.29 \\
ZoomSearch~\cite{zoomsearch} & arXiv 2025 & 8B & \cmark & 53.43 & 11.18 & \rkone{26.10} & 17.90 & \rktwo{24.52} & 25.88 & 49.93 & \rkone{24.08} & 29.13 & 29.39 \\
HiDe~\cite{hide} & ICML 2026 & 8B & \cmark & 56.87 & 13.34 & \rkthree{25.10} & 15.80 & 22.70 & 31.64 & \rkthree{55.82} & \rkthree{19.59} & \rkthree{30.11} & 30.82 \\
AttWarp~\cite{attwarp} & ICLR 2026 & 8B & \cmark & 59.50 & 15.43 & 22.50 & 16.80 & 19.15 & 28.25 & \rkone{57.52} & 16.73 & 29.49 & 30.59 \\
WeaveEarth~\cite{weaveearth} & ACM MM 2026 & 8B & \cmark & \rkone{64.70} & 11.43 & 18.20 & 15.10 & 17.02 & \rkone{44.29} & 54.12 & 11.43 & 29.54 & \rkfour{31.12} \\
\midrule
\multicolumn{1}{@{}>{\columncolor{oursrow}[0pt][\tabcolsep]}l}{\textbf{\method}} & \multicolumn{1}{>{\columncolor{oursrow}}l}{Ours} & \multicolumn{1}{>{\columncolor{oursrow}}c}{8B} & \multicolumn{1}{>{\columncolor{oursrow}}c}{\cmark} & \multicolumn{1}{>{\columncolor{oursrow}}c}{\rkfour{59.90}} & \multicolumn{1}{>{\columncolor{oursrow}}c}{15.51} & \multicolumn{1}{>{\columncolor{oursrow}}c}{23.60} & \multicolumn{1}{>{\columncolor{oursrow}}c}{\rkfour{19.70}} & \multicolumn{1}{>{\columncolor{oursrow}}c}{\rkfour{22.80}} & \multicolumn{1}{>{\columncolor{oursrow}}c}{30.51} & \multicolumn{1}{>{\columncolor{oursrow}}c}{\rktwo{56.34}} & \multicolumn{1}{>{\columncolor{oursrow}}c}{\rktwo{20.82}} & \multicolumn{1}{>{\columncolor{oursrow}}c}{\rkone{31.15}} & \multicolumn{1}{>{\columncolor{oursrow}[\tabcolsep][0pt]}c@{}}{\rkone{31.99}} \\
\bottomrule
\end{tabular}}%
\addtolength{\tabcolsep}{\dimexpr(\linewidth-\wd0)/26\relax}\fi%
\begin{adjustbox}{max width=\linewidth}
\begin{tabular}{@{}llcccccccccccc@{}}
\toprule
Method & Venue & MS & TF & R/U & Count & Reas. & Stat. & Cat. & Shape & Color & Bkg. & AA & Avg. \\
\midrule
\multicolumn{14}{@{}l}{\textbf{\textit{General MLLMs, Direct Answer}}} \\
IXC-2.5~\cite{ixc25} & arXiv 2024 & 7B & \xmark & 53.59 & 14.10 & 22.00 & 14.80 & 19.86 & 16.38 & 49.41 & 15.51 & 25.71 & 26.80 \\
Qwen2-VL~\cite{qwen2vl} & arXiv 2024 & 7B & \xmark & 59.19 & \rkfour{18.68} & 20.60 & 9.40 & 19.86 & 12.20 & 47.06 & \rkfour{19.18} & 25.77 & 26.95 \\
Qwen2.5-VL~\cite{qwen25vl} & arXiv 2025 & 7B & \xmark & 49.52 & 14.43 & 19.70 & 12.40 & 17.83 & 15.25 & 51.90 & 18.37 & 24.93 & 25.46 \\
Qwen2.5-VL~\cite{qwen25vl} & arXiv 2025 & 32B & \xmark & 56.31 & 14.85 & 22.80 & \rkone{22.20} & \rkthree{24.01} & 17.40 & 50.98 & 18.78 & 28.42 & 29.46 \\
InternVL3~\cite{internvl3} & arXiv 2025 & 8B & \xmark & 56.39 & 17.93 & 19.60 & 13.60 & 14.99 & 14.35 & 50.98 & 10.61 & 24.81 & 26.51 \\
LLaVA-OV-1.5~\cite{llavaov15} & arXiv 2025 & 8B & \xmark & 55.27 & \rktwo{20.02} & 22.50 & 9.50 & 18.24 & 13.45 & 46.93 & \rkfour{19.18} & 25.64 & 26.69 \\
\midrule
\multicolumn{14}{@{}l}{\textbf{\textit{Remote Sensing MLLMs}}} \\
SkySenseGPT~\cite{skysensegpt} & arXiv 2024 & 7B & \xmark & \rktwo{62.94} & 10.51 & 16.50 & 10.20 & 13.68 & 23.95 & 22.48 & 8.16 & 21.05 & 23.46 \\
EarthDial~\cite{earthdial} & CVPR 2025 & 4B & \xmark & 50.64 & 10.93 & 15.50 & 8.80 & 11.14 & 5.54 & 36.47 & 7.35 & 18.30 & 19.96 \\
GeoZero~\cite{geozero} & arXiv 2025 & 8B & \xmark & 46.01 & \rkthree{19.35} & 21.00 & \rktwo{20.70} & 16.11 & \rktwo{38.87} & 48.24 & 13.47 & 27.97 & 29.05 \\
RemoteReasoner~\cite{remotereasoner} & AAAI 2026 & 7B & \xmark & 44.25 & 6.01 & 10.90 & 2.10 & 9.42 & 1.81 & 21.05 & 5.31 & 12.61 & 14.17 \\
Geo-R1~\cite{geor1} & ICML 2026 & 7B & \xmark & 50.00 & 6.59 & 9.50 & 4.60 & 2.43 & 27.12 & 32.03 & 2.86 & 16.89 & 18.57 \\
RS-EoT~\cite{rseot} & CVPR 2026 & 7B & \xmark & 45.21 & 18.18 & 18.00 & 10.50 & 11.96 & \rkfour{34.92} & 38.30 & 11.02 & 23.51 & 24.76 \\
\midrule
\multicolumn{14}{@{}l}{\textbf{\textit{UHR Methods, Trained}}} \\
Coarse-to-Fine~\cite{lrsvqa} & ICCV 2025 & 7B & \xmark & 52.56 & \rkone{27.61} & 18.10 & 13.80 & 14.59 & 13.67 & 44.05 & 14.29 & 24.83 & 26.52 \\
Chain-of-Focus~\cite{chainoffocus} & arXiv 2025 & 7B & \xmark & 49.20 & 16.85 & 22.30 & 12.60 & 18.84 & 34.80 & 45.88 & 18.37 & 27.36 & 28.05 \\
VLM-R3~\cite{vlmr3} & NeurIPS 2025 & 7B & \xmark & 52.48 & 18.43 & 16.00 & 5.10 & 12.06 & 27.91 & 49.54 & 8.57 & 23.76 & 25.30 \\
ZoomEarth~\cite{zoomearth} & CVPR 2026 & 3B & \xmark & 37.46 & 14.43 & 16.80 & 9.00 & 12.06 & \rkthree{37.06} & 27.97 & 9.80 & 20.57 & 21.61 \\
GeoEyes~\cite{geoeyes} & arXiv 2026 & 7B & \xmark & 54.47 & 8.67 & 11.40 & 7.80 & 11.14 & 26.78 & 30.59 & 6.53 & 19.67 & 21.48 \\
Q-Zoom~\cite{qzoom} & TPAMI 2026 & 7B & \xmark & 51.92 & 15.60 & 20.90 & 14.70 & 17.53 & 11.86 & 55.29 & 17.14 & 25.62 & 26.40 \\
\midrule
\multicolumn{14}{@{}l}{\textbf{\textit{UHR Methods, Training-Free}}} \\
ZoomEye~\cite{zoomeye} & EMNLP 2025 & 8B & \cmark & \rkthree{60.86} & 18.10 & \rktwo{25.20} & 15.30 & \rkone{24.62} & 22.82 & \rkfour{55.69} & 18.37 & \rktwo{30.12} & \rktwo{31.37} \\
ViCrop~\cite{vicrop} & ICLR 2025 & 8B & \cmark & 59.03 & 17.51 & \rkfour{23.70} & \rkthree{19.80} & 20.16 & 28.36 & 55.29 & 16.73 & \rkfour{30.07} & \rkthree{31.34} \\
Zoom-Refine~\cite{zoomrefine} & arXiv 2025 & 8B & \cmark & 59.74 & 12.26 & 20.10 & 17.70 & 17.83 & 31.75 & 49.93 & 14.69 & 28.00 & 29.29 \\
ZoomSearch~\cite{zoomsearch} & arXiv 2025 & 8B & \cmark & 53.43 & 11.18 & \rkone{26.10} & 17.90 & \rktwo{24.52} & 25.88 & 49.93 & \rkone{24.08} & 29.13 & 29.39 \\
HiDe~\cite{hide} & ICML 2026 & 8B & \cmark & 56.87 & 13.34 & \rkthree{25.10} & 15.80 & 22.70 & 31.64 & \rkthree{55.82} & \rkthree{19.59} & \rkthree{30.11} & 30.82 \\
AttWarp~\cite{attwarp} & ICLR 2026 & 8B & \cmark & 59.50 & 15.43 & 22.50 & 16.80 & 19.15 & 28.25 & \rkone{57.52} & 16.73 & 29.49 & 30.59 \\
WeaveEarth~\cite{weaveearth} & ACM MM 2026 & 8B & \cmark & \rkone{64.70} & 11.43 & 18.20 & 15.10 & 17.02 & \rkone{44.29} & 54.12 & 11.43 & 29.54 & \rkfour{31.12} \\
\midrule
\multicolumn{1}{@{}>{\columncolor{oursrow}[0pt][\tabcolsep]}l}{\textbf{\method}} & \multicolumn{1}{>{\columncolor{oursrow}}l}{Ours} & \multicolumn{1}{>{\columncolor{oursrow}}c}{8B} & \multicolumn{1}{>{\columncolor{oursrow}}c}{\cmark} & \multicolumn{1}{>{\columncolor{oursrow}}c}{\rkfour{59.90}} & \multicolumn{1}{>{\columncolor{oursrow}}c}{15.51} & \multicolumn{1}{>{\columncolor{oursrow}}c}{23.60} & \multicolumn{1}{>{\columncolor{oursrow}}c}{\rkfour{19.70}} & \multicolumn{1}{>{\columncolor{oursrow}}c}{\rkfour{22.80}} & \multicolumn{1}{>{\columncolor{oursrow}}c}{30.51} & \multicolumn{1}{>{\columncolor{oursrow}}c}{\rktwo{56.34}} & \multicolumn{1}{>{\columncolor{oursrow}}c}{\rktwo{20.82}} & \multicolumn{1}{>{\columncolor{oursrow}}c}{\rkone{31.15}} & \multicolumn{1}{>{\columncolor{oursrow}[\tabcolsep][0pt]}c@{}}{\rkone{31.99}} \\
\bottomrule
\end{tabular}
\end{adjustbox}
\tablenote{\textwidth}{Venue gives where the cited work was published (arXiv for preprints), MS the model size of the MLLM, and TF marks training-free methods. Categories are rural or urban (R/U), counting (Count), reasoning (Reas.), object status (Stat.), object category (Cat.), object shape (Shape), object color (Color), and object background (Bkg.). AA is the mean over the categories and Avg.\ the accuracy over the $7{,}333$ questions. \rklegend{}}
\end{table*}

\subsection{Gains by Evidence Size}
\label{sec:supp_evsize}
\Cref{fig:supp_analysis}(b) groups the questions with annotated evidence by the share of the image it covers, and \method improves on its overview in every group, with larger gains on small evidence.
On LRS-GRO the gain reaches $4.5$ points on the smallest evidence, below $0.1\%$ of the image.
On XLRS-Bench, whose evidence covers a median of $0.009\%$ of the image, the gains reach $24.8$ to $36.5$ points, and accuracy rises from $46.1$ to $82.6\%$ for evidence of $0.01$ to $0.1\%$ of the image, from $58.0$ to $82.8\%$ above $0.1\%$, and from $36.8$ to $64.1\%$ below $0.01\%$, where the overview gives the evidence less than one token.
Small evidence receives few tokens in the overview, so reading it at native resolution within the focused scene appears to help especially where the evidence is small, as on XLRS-Bench.

\subsection{Inference Cost and Reliability}
\label{sec:supp_cost}
\method answers a question in $3.63$\,s on one A100 GPU, and each view stays within the token budget of the overview, so its token count does not grow with image size.
Per question, the overview is prefilled once for the first pass and the generated box, and $V$ and $[\bar V,Z]$ are read once each, while the default attention is read once per image and shared by its questions, $10.7$ on average on LRS-GRO. Over the plain crop $[O,Z]$, \method mainly adds the focused view and gains $3.97$ points in the mean, whereas enlarging the overview to $2.25$ times its tokens gains $1.20$ (\cref{tab:ablation}).
Measured against the overview answer, its time is less than half that of ZoomSearch~\cite{zoomsearch}.
A paired bootstrap over source images ($1{,}000$ resamples), keeping the questions of an image together, places the $95\%$ interval of its margin over the closest compared method above zero on LRS-GRO, MME-RS, and XLRS-Bench, at $[0.48, 1.69]$ over HiDe on the $9{,}734$ LRS-GRO questions from $908$ images and $[3.40, 7.46]$ over GeoEyes on XLRS-Bench.

\section{Additional Fine-Grained Results}
\begin{figure*}[!tp]
\centering
\includegraphics[width=\textwidth]{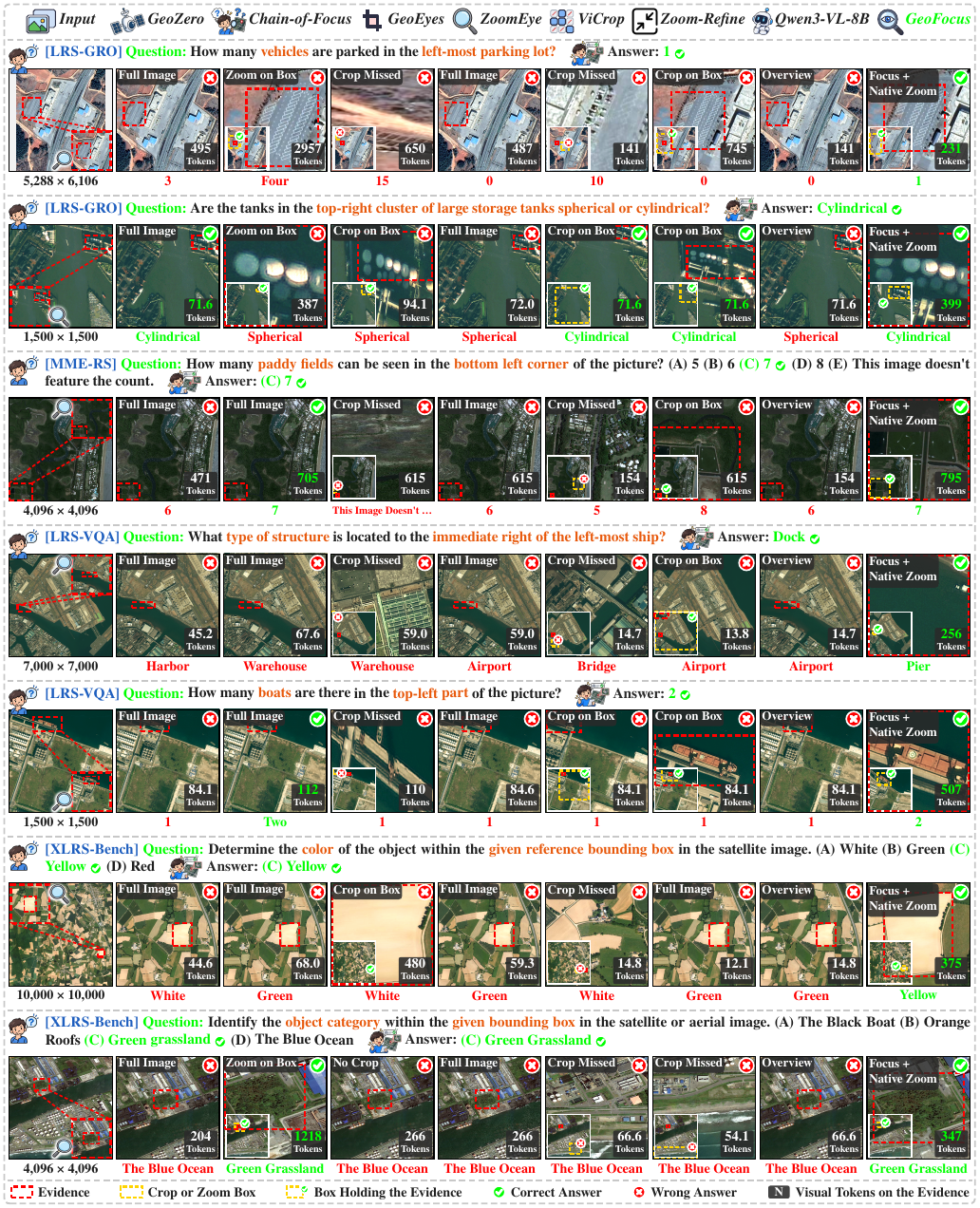}
\caption{Qualitative examples on the four benchmarks, with the input and the views, evidence tokens, and answers of eight methods. On MME-RealWorld-RS and LRS-VQA the red box marks the region that \method locates.}
\label{fig:suppvis_all}
\end{figure*}
\label{sec:supp_full}

\subsection{Results on LRS-GRO}
\label{sec:supp_full_lrsgro}
\Cref{tab:supp_lrsgro_all} reports the question types of LRS-GRO~\cite{zoomearth} at its global, region, and object levels.
\method leads in average accuracy ($61.76$), ahead of HiDe ($60.66$), and it leads at the region and object levels ($52.31$ and $58.28$) while staying within $0.04$ points of the leading method at the global level (\cref{tab:main}).
GeoEyes~\cite{geoeyes}, the closest compared method on XLRS-Bench, reaches $42.98$ here, as it answers about $40\%$ of the region- and object-level questions with a full sentence although the prompt asks for a word or phrase, and the official matching counts such answers as incorrect.
At the global level, it leads on scene type ($92.04$), as the focused view keeps the cues of the whole scene.
At the region level, it leads on region status ($75.54$), and at the object level on object state ($76.95$) and position ($19.22$).

\subsection{Results on MME-RealWorld-RS}
\label{sec:supp_full_mme}
The three categories of MME-RealWorld-RS~\cite{mmerealworld}, color, counting, and position, form the columns of \cref{tab:main}.
\method leads in average accuracy ($60.19$), $1.90$ points above the remote sensing MLLM GeoZero, and it leads the training-free methods by $6.61$ points.
On color it leads with $70.12$, $2.55$ points ahead of ZoomEye ($67.57$), as the focused view magnifies the queried object within the scene.
It also leads on position ($73.19$).
On counting it again leads ZoomEye, the closest training-free method in this column, by $6.93$ points, as the native view resolves the small objects of the region, and on position the focused view keeps the whole scene.
Since every question offers an option stating that the target is absent, these results suggest that the model both finds and reads the queried object.

\subsection{Results on LRS-VQA}
\label{sec:supp_full_lrsvqa}
\Cref{tab:main_lrsvqa} reports the eight question categories of LRS-VQA~\cite{lrsvqa}.
\method leads in both Avg.\ ($31.99$) and the category-averaged accuracy ($31.15$), ahead of ZoomEye ($31.37$ and $30.12$), the closest compared method on both.
Object shape gains $13.33$ points over the backbone, from $17.18$ to $30.51$, likely as its answers depend on details of small objects that the native view restores.

\section{Additional Qualitative Results}
\label{sec:supp_qual}

\label{sec:supp_compare}
\Cref{fig:suppvis_all} shows seven further questions of the four benchmarks, two from each but MME-RealWorld-RS, with the views of the eight methods of \cref{fig:qualitative}, chosen by a fixed rule on images that appear in no other figure.
On MME-RealWorld-RS and LRS-VQA, whose questions come with answers alone, the red box marks the region that \method locates.
Across the seven questions, on images of $1{,}500$ to $10{,}000$ pixels per side, the overview gives the evidence or the located region $14.7$ to $153.9$ visual tokens and the native view of \method $231$ to $795$, enough to count vehicles, boats, and fields and to read colors, categories, and shapes that the overview leaves unresolved.
On LRS-GRO, the native view gives the left-most parking lot $231$ tokens, where the overview gives $141$, and \method counts its single vehicle, and it reads the top-right storage tanks with $399$ tokens against $71.6$ and identifies them as cylindrical.
On MME-RealWorld-RS, the bottom-left corner receives $795$ tokens, and \method counts its seven paddy fields.
On LRS-VQA, the structure to the right of the left-most ship rises from $14.7$ tokens in the overview to $256$, and the top-left part with its two boats from $84.1$ to $507$.
On XLRS-Bench, the boxed object receives $375$ tokens, about $25$ times the $14.8$ of the overview, which reveals its yellow color, and the boxed grassland rises from $66.6$ to $347$ tokens.
In these cases, the focused view keeps the scene around the located region, so references such as the left-most ship or the bottom-left corner stay in view.

\end{document}